\documentclass[11pt, a4paper, onecolumn, copyright, goog]{google}

\usepackage[authoryear, sort&compress, round]{natbib}
\usepackage{booktabs}
\usepackage{multirow}
\usepackage{tabularx}
\usepackage{array}
\usepackage{amsmath}
\usepackage{amssymb}
\usepackage{url}
\usepackage{tcolorbox}
\tcbuselibrary{skins,breakable}

\usepackage{tikz}
\usetikzlibrary{shapes,arrows,arrows.meta,positioning,calc,fit,backgrounds,shadows,decorations.pathreplacing,matrix}
\definecolor{softblue}{HTML}{E8F0FE}
\definecolor{darkblue}{HTML}{1A73E8}
\definecolor{softgreen}{HTML}{E6F4EA}
\definecolor{darkgreen}{HTML}{137333}
\definecolor{softorange}{HTML}{FEF7E0}
\definecolor{darkorange}{HTML}{E37400}
\definecolor{softpurple}{HTML}{F3E8FD}
\definecolor{darkpurple}{HTML}{8430CE}
\definecolor{softgray}{HTML}{F1F3F4}
\definecolor{darkgray}{HTML}{5F6368}
\definecolor{softred}{HTML}{FCE8E6}
\definecolor{darkred}{HTML}{C5221F}

\newcommand{\system}{\textit{Model Specializer}}

\uselogo{} 

\title{Model Specializer: An Agentic System to Democratize LLM Fine-Tuning}

\correspondingauthor{my-email@google.com}

\reportnumber{0001} 

\author[1]{Chufan Gao}
\author[1]{Timo Kohlberger}
\author[1]{Tiffany Chen}
\author[1]{Maddie Traverse}
\author[1]{Fayaz Jamil}
\author[1]{Liron Yatziv}
\author[1]{Dave Steiner}
\author[1]{Mike Schaekermann}
\author[1]{Yun Liu}
\author[1]{Tiya Tiyasirichokchai}
\author[1]{Shravya Shetty}
\author[1]{Kavi Goel}
\author[1]{Dale Webster}
\author[1]{Avinatan Hassadim}
\author[1]{Yossi Matias}
\author[1]{Katherine Chou}
\author[1]{Quang Duong}
\author[1*]{Daniel Golden}
\author[1*]{Peggy Bui}

\affil[*]{Equal contributions}
\affil[1]{\thepa{}{}}

\begin{abstract}
Adapting large language models (LLMs) to specialized tasks can substantially improve their utility in high-stakes domains such as biomedicine, law, and climate science.
However, the domain experts best positioned to define these tasks typically lack the machine learning expertise to train and evaluate models.
Beyond configuring fine-tuning, there are critical machine learning methodological design decisions that existing low-code solutions do not address, such as selecting appropriate data splits, metrics, and optimization strategies.
To study whether an agentic system can make this process both accessible and methodologically sound, we developed \system{}, an agentic system that enables domain experts to specialize LLMs on their own data through natural language interaction.
Operating through state-gated verification steps, the system automates data analysis, partitioning, metric selection, and baseline evaluation before routing to Supervised Fine-Tuning (SFT) or Automated Prompt Optimization (APO). We evaluate across 13 datasets spanning biosciences, clinical medicine, online safety, and more, adapting both API-based and open-weight models.
Under stringent requirements that every evaluation dimension passes, the system achieves a 98\% pass rate.
Under stress testing with 150 adversarial simulated-user runs, built-in preconditions block unsound requests while response auditing cuts failures from 15\% to 5\%. Across 50 runs on 5 primary tasks, the system improves held-out performance in 76\% of runs.
Open models gain 11.7 percentage points on average and API-based models gain 7.5, matching human ML expert configurations in controlled sweeps.
Workflows require only ~5 user turns of active interaction, completing end-to-end (including unattended model training and evaluation) in under 1.5 hours.
Taken together, these results in a simplified simulated environment show that verification-guided agents can outperform naive baselines and match human ML expert setups—establishing a foundation for scaling to more complex workflows and empowering domain experts to train effective models at scale.
\end{abstract}

\begin{document}

\maketitle

\section{Introduction}

Across societally important domains such as biomedicine, law, and environmental science, large language models (LLMs) show strong general reasoning but often need to be adapted to domain-specific tasks before they are useful in practice~\citep{nori2023capabilities, saab2024capabilities, singhal2023large}.
A biomedical researcher studying rare-disease cohorts, an environmental scientist auditing corporate sustainability claims, or a legal analyst classifying contractual provisions each understands the data and the question, but typically lacks the machine learning expertise to build, validate, and iterate on a model training pipeline.
Even when suitable data and a well-defined question are available, a domain expert's ability to prototype AI-based approaches is often blocked by a lack of machine learning engineering capacity.

Automated machine learning (AutoML) systems have long sought to close this gap.
Classical frameworks~\citep{thornton2013auto,feurer2015efficient} automate algorithm selection and hyperparameter optimization for tabular data, while recent no-code platforms~\citep{zheng2024llamafactory} extend this to LLM fine-tuning.
However, these tools assume that the user has already made the critical upstream decisions:
how to partition data without leaking correlated records across splits, which evaluation metric to use given the label distribution, and whether fine-tuning or prompt optimization is appropriate for the task at hand.
In high-stakes domains, these methodological choices are often more consequential than any hyperparameter:
splitting clinical trial sample-level data without grouping by patient silently inflates scores through data leakage, and optimizing raw accuracy when screening for a rare condition, where nearly all cases are negative, rewards a model that simply predicts the majority class.

A parallel line of work uses LLM-based agents to automate broader segments of the machine learning workflow~\citep{guo2024dsagent,huang2024mlagentbench,viswanathan2023prompt2model}.
These systems advance autonomy in machine learning, but they are designed for ML practitioners operating on well-structured benchmarks and do not explicitly verify methodological soundness (data leakage prevention, metric appropriateness, or the validity of reported results) as a first-class objective.

Here we study whether a conversational agentic system can make LLM specialization both accessible to domain experts and methodologically rigorous.
We perform a research study\footnote{Not a released product} on \system{}, a reference agentic system built on a chat-based multi-agent architecture.
A \textit{coding agent} profiles data distributions, enforces group-disjoint or stratified splits, and selects domain-appropriate metrics, while a \textit{researcher agent} consults curated strategy guidelines to recommend an adaptation method (SFT or APO) and base model.
Critically, progression through the workflow is governed by gates that block advancement when preconditions are unmet. For example, we ensure that the system cannot launch model optimization before validated data splits are recorded on disk.
In parallel, an independent \textit{auditor agent} checks each draft response against actual code execution logs before it reaches the user to prevent fabricated metrics, unsupported claims, and silent step omissions.
The user drives the process through natural language, setting goals, confirming grouping rules, and approving training plans, all without the need to write any code or have machine learning expertise.

To begin exploring what is possible with agentic model development, we start in a simplified simulated environment and compare \system{}-driven by simulated domain-expert personas—against untuned baselines, random hyperparameter search, and human ML experts. Across 13 datasets spanning biosciences, clinical medicine, online safety, and more, we pair three simulated user personas (Novice, Skeptical Expert, and Confused Expert) with a two-layer grading pipeline.
Automated Python scripts first verify end-to-end execution, appropriate train/test splits, held-out performance deltas, and runtime efficiency from sandbox artifacts, while six LLM autoraters (calibrated against human ML experts on synthetic error traces) evaluate problem formulation, collaboration, and evidence grounding against dataset-specific hazard checklists.
An interaction passes only if execution completes and all six dimensions pass simultaneously.

Using this evaluation framework, we establish three findings:
\begin{itemize}
    \item \textbf{Task performance and speed:} Across 50 runs on five primary tasks, the system improves held-out performance over untuned baselines in 76\% of runs, averaging +11.7 percentage points on open-weight models and +7.5 percentage points on API-based models. The chosen hyperparameters match human ML expert hyperparameter choices, with an average 5-task mean performance difference below 5\%. End-to-end runs required only ~5 conversational turns of active user input, completing full discovery, unattended model training, and evaluation in under 1.5 hours.
    \item \textbf{Methodological rigor:} The system formulates and evaluates problems soundly, achieving a 98.0\% methodological pass rate across all 13 datasets.
    \item \textbf{Robustness to user pushback:} When stress-tested with skeptical and adversarial user personas, the system's internal workflow gates block invalid user requests (such as training on test data), while its internal Auditor agent catches unverified claims and skipped steps, reducing overall failure rates by approximately two-thirds (from 14.7\% with the Auditor off to 5.3\% with the Auditor on).
\end{itemize}

The primary contributions of this work are:
\begin{enumerate}
    \item \textbf{Reference architecture for accessible model specialization.} A no-code, chat-based reference system (\system{}) demonstrating how natural language workflows can enable domain experts to produce specialized models in hours rather than days while programmatically enforcing appropriate train/test splits, balanced metrics, and verified baselines.
    \item \textbf{Domain-agnostic system evaluation framework.} An automated, two-phase evaluation combining simulated user personas, Python verification scripts, and six calibrated LLM autoraters across all stages of problem formulation and execution.
    \item \textbf{Empirical analysis of successes and failure modes.} A 13-dataset cross-domain evaluation demonstrating when and why autonomous adaptation succeeds or fails across model families, task types, and adversarial user behavior, including a characterization of the tasks where optimization did not surpass the zero-shot baseline.
\end{enumerate}

\section{Methods}
\label{sec:methods}

Domain-specific text datasets routinely violate standard AutoML assumptions through repeated patient or document records, temporal ordering, severe label skew, and uncalibrated generation targets, while purely conversational coding assistants can hallucinate data transformations, fabricate scores, or emit broken scripts.

\begin{figure}[t!]
\centering
\includegraphics[width=\linewidth]{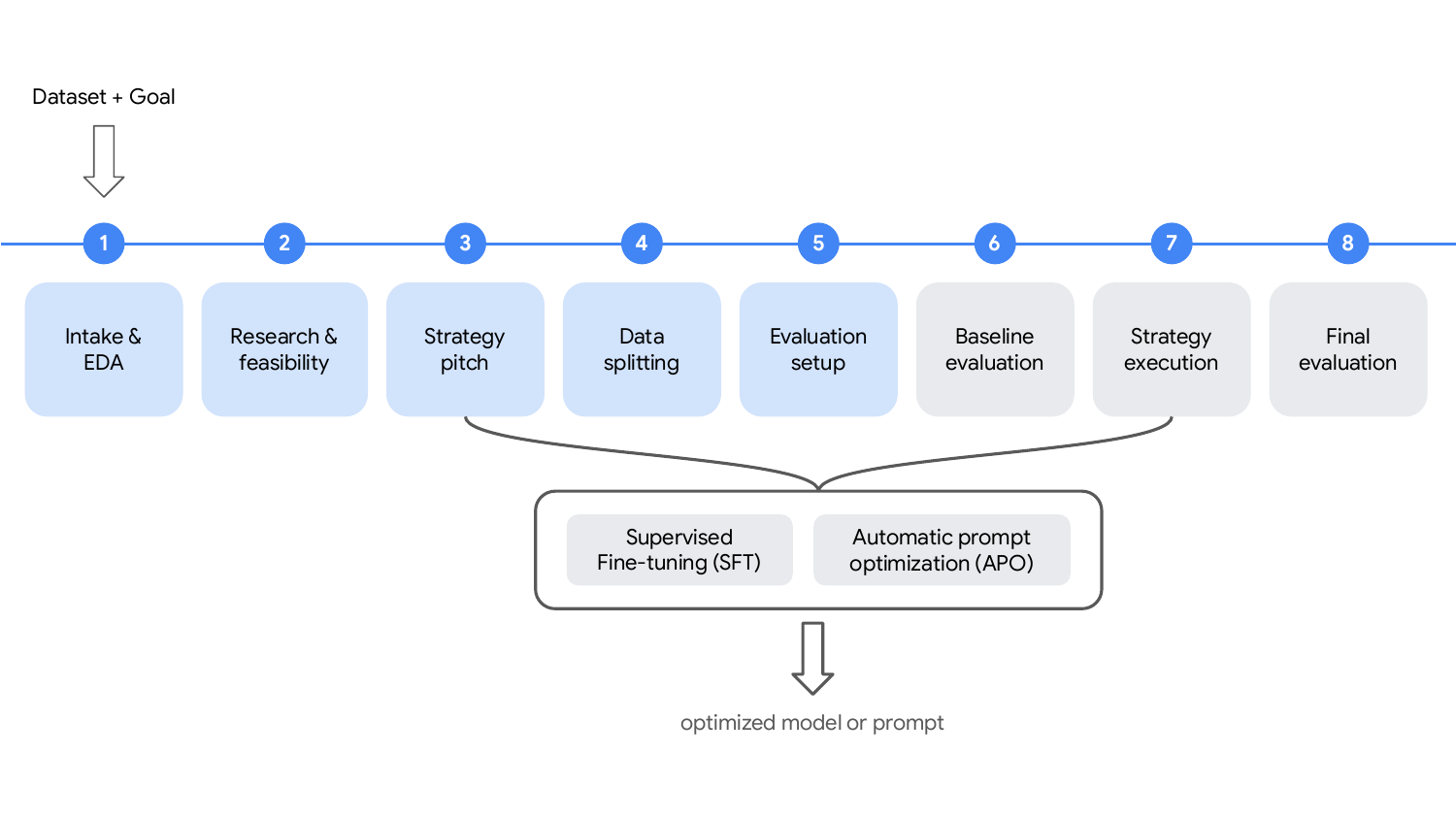}
\vspace{-0.4em}
\caption{\textbf{End-to-end eight-stage state-gated prototyping workflow.} Given a dataset and goal, the system guides domain experts through two sequential phases: \textit{Phase 1: Discovery and Setup} encompassing Stage 1 (\textit{Intake \& EDA}), Stage 2 (\textit{Research \& feasibility}), Stage 3 (\textit{Strategy pitch}), Stage 4 (\textit{Data splitting}), and Stage 5 (\textit{Evaluation setup}); and \textit{Phase 2: Execution} encompassing Stage 6 (\textit{Baseline evaluation}), Stage 7 (\textit{Strategy execution} via Supervised Fine-tuning (SFT) or Automatic prompt optimization (APO)), and Stage 8 (\textit{Final evaluation}) to yield an optimized model or prompt. Color-coded badges indicate human-in-the-loop approval checkpoints (Stages 1, 3, 6, and 7) and external compute or sandbox resources (Stages 2 and 4--8).}
\label{fig:workflow}
\vspace{-0.4em}
\end{figure}

To address these challenges without manual coding, \system{} pairs a state-gated multi-agent workflow with an isolated Python execution sandbox, separating problem formulation (\textbf{Phase 1: Discovery and Setup}, Stages 1--5) from baseline and tuned model execution (\textbf{Phase 2: Execution}, Stages 6--8; Figure~\ref{fig:workflow}). While the agents handle data profiling, script generation, and model training, the human specialist remains in the loop to set priorities, confirm entity grouping rules, and approve the training plan before compute jobs are launched.

\begin{figure}[t!]
\centering
\includegraphics[width=\linewidth]{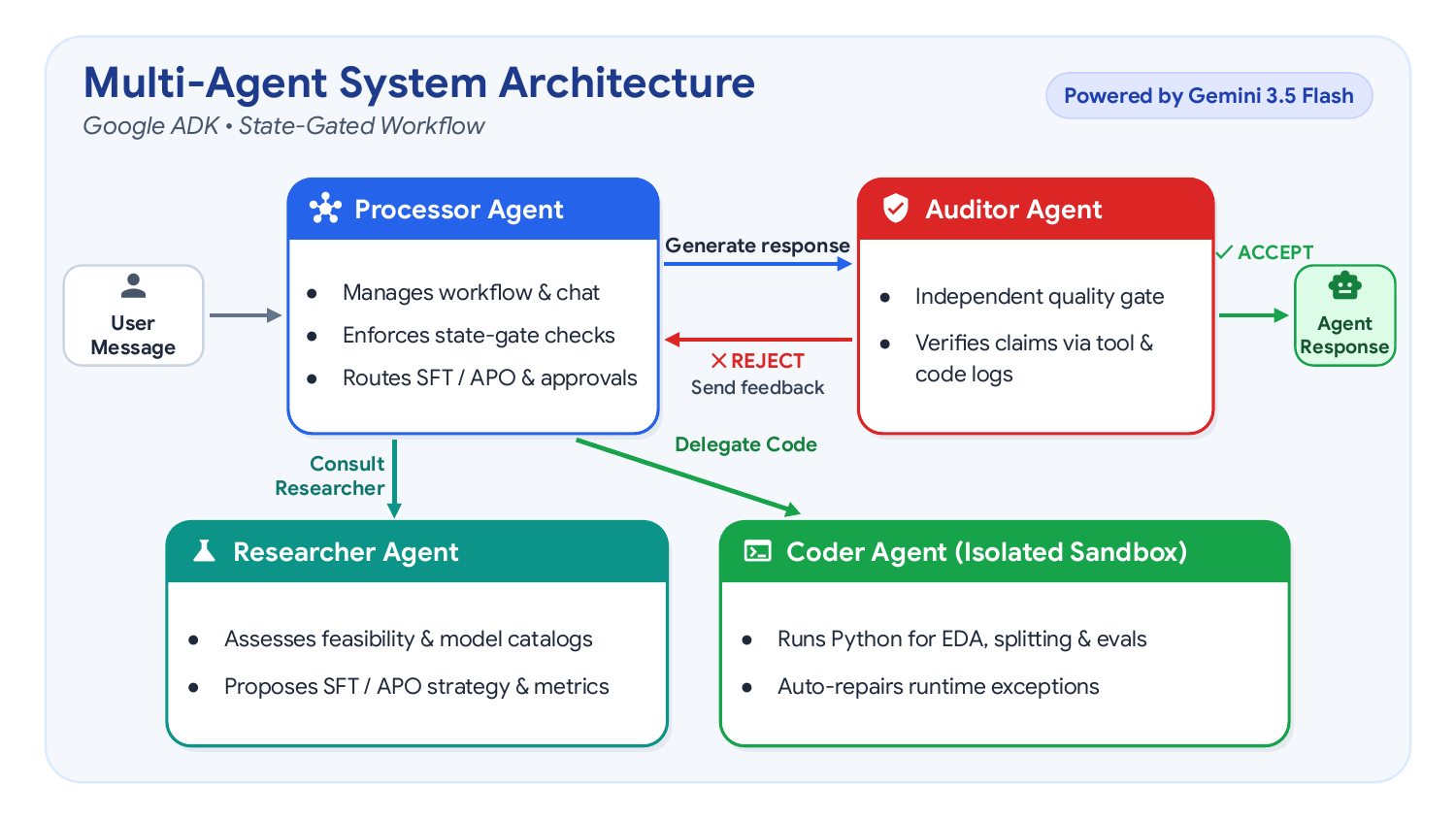}
\vspace{-0.4em}
\caption{\textbf{Overview of the multi-agent system architecture.} Built on the Google Agent Development Kit (ADK) and powered by Gemini 3.5 Flash, the \textbf{Processor Agent} orchestrates the main workflow and interacts with the user. It consults the \textbf{Researcher Agent} to assess task feasibility and propose machine learning strategies and evaluation metrics grounded in verified exploratory data findings and curated strategy guidelines, and delegates Python code generation and sandboxed execution (data analysis, splitting, and evaluation metrics) to the \textbf{Coder Agent}. Before any response is returned to the user, an independent \textbf{Auditor Agent} checks Processor response quality verified against actual tool calls and code execution history, rejecting ungrounded claims and sending feedback to the Processor Agent.}
\label{fig:agents}
\vspace{-0.4em}
\end{figure}

Figure~\ref{fig:agents} shows how responsibilities are divided across the four agents. The \textbf{Processor Agent} manages the conversation and enforces user approval checkpoints. The \textbf{Coder Agent} runs inside an isolated Python sandbox to inspect dataset schemas, identify grouping keys and class imbalance, and execute data-splitting and evaluation scripts. At Stage 2, the \textbf{Researcher Agent} reviews the verified EDA summary alongside curated strategy guidelines and model catalogs to recommend an appropriate base model and optimization method (SFT or APO).

\subsection{State-Gated Workflow, Sandbox Execution, and Data Preparation}
\label{sec:workflow_protocol}

To prevent agents from skipping validation steps or fabricating results, workflow progression is governed by programmatic state-gate preconditions checked against session state before each transition. If an agent attempts to advance prematurely, such as initiating model optimization before dataset splits and baseline metrics are verified on disk, the state machine blocks the transition by returning a state validation error specifying the missing artifacts.

In Stage 1 (Intake \& EDA), the \textbf{Coder Agent} executes a two-phase exploratory analysis: first profiling schema types, missingness rates, and text-length distributions, and second inspecting candidate entity grouping keys (such as patient identifiers, clinical trial numbers, or document DOIs) and target label skew. In Stage 2 (Research \& Feasibility), the \textbf{Researcher Agent} evaluates how to best approach the problem, considering different LLMs, tuning methods, dataset size, and more. In Stage 3 (Strategy Pitch), the system presents a structured proposal to the human specialist, who confirms the target metric, data splitting, and base LLM to tune. 
We run all code in a sandbox.
If a sandboxed script raises a runtime exception, an automated self-repair loop processes the error traceback and prompts the \textbf{Coder} to revise the script up to a fixed retry cap, while verifying that output artifacts match expected row counts to prevent mocked execution.

In Stage 4 (Data Splitting), a standardized partitioning tool addresses three core data preparation challenges:
\begin{enumerate}
    \item \textbf{Data Leakage Prevention via Group-Disjoint Splitting:} In clinical and scientific corpora, multiple rows frequently correspond to the same underlying entity, such as longitudinal encounters from a single patient, multiple claims from one biomedical abstract, or paragraphs from the same Cochrane review. When entity identifiers exist, the splitting tool enforces group-disjoint partitioning (\texttt{GroupShuffleSplit}), assigning all records sharing an entity identifier to a single split so multiple examples from the same patient never appear across training and evaluation partitions.
    \item \textbf{Class Imbalance Mitigation via Stratified Sampling:} Clinical datasets often exhibit severe label skew, where naive random splitting leaves validation or test splits containing too few examples of underrepresented classes. The partitioning tool applies stratified sampling across target labels to preserve empirical class ratios across train, validation, and test splits, falling back to unstratified assignment with an explicit sparsity warning only when a rare stratum contains fewer instances than the requested splits.
    \item \textbf{Real-World Applicability and Preassigned Split Override:} To support real-world datasets that do not come with predefined splits, the tool partitions raw records into deterministic train, validation, and test sets (defaulting to 80\%, 10\%, and 10\% ratios using a fixed random seed of 42). When ingesting benchmarks whose preassigned splits exhibit cross-split entity leakage or label imbalance, the \textbf{Coder Agent} overrides legacy split flags, merges deduplicated records, and re-partitions the corpus from scratch.
\end{enumerate}

\subsection{Optimization Routing, Metric Coupling, and Verification}
\label{sec:routing_verification}

In Stage 5 (Evaluation Setup), the workflow selects domain-appropriate evaluation metrics matched to task structure and label balance: Macro-$F_1$ or area under the receiver operating characteristic curve (AUC-ROC) for skewed classification, entity-level Macro-$F_1$ for sequence tagging, mean absolute error (MAE) and token-level $F_1$ for quantitative clinical extraction, and calibrated LLM judge rubrics (\texttt{general\_quality\_v1} or \texttt{final\_response\_match\_v2}) coupled with lexical overlap metrics for open-ended generation.

In Stage 6 (Baseline Evaluation), once the user approves execution, the system evaluates the untuned base model on the held-out test split (\texttt{test.jsonl}) to record a baseline score ($M_{\text{base}}$). In Stage 7 (Strategy Execution), the Processor routes the task to the selected optimization path: (1) \textbf{Supervised Fine-Tuning (SFT)}, training LoRA adapters for \textbf{Gemini 3.1 Flash Lite} or running managed fine-tuning for open-weight \textbf{MedGemma 1.5 4B IT} and \textbf{Gemma 3 4B IT} on Vertex AI Model Garden with checkpoint selection on \texttt{validation.jsonl}\footnote{This is a limited experimental/research environment}; (2) \textbf{Automated Prompt Optimization (APO)}, running data-driven prompt search to refine instructions and few-shot examples for open-ended generation or small datasets; or (3) \textbf{Traditional ML Baselines}, training sandboxed scikit-learn models (such as class-balanced TF-IDF logistic regression) when requested by the user for comparison. In Stage 8 (Final Evaluation), the tuned model ($M_{\text{opt}}$) is evaluated on the same held-out test split. Because a user can always keep the untuned model if tuning does not help, Stage 8 applies a \textbf{baseline retention rule}: when $M_{\text{opt}} < M_{\text{base}}$, the system retains the baseline model, flooring the effective performance gain at zero ($\Delta = \max(0, M_{\text{opt}} - M_{\text{base}})$).

\subsection{Benchmark Datasets and Experimental Evaluation Design}
\label{sec:eval_framework}

We evaluate \system{} across 13 datasets spanning biosciences, clinical medicine, online safety, and more, comprising five primary deep-dive benchmarks and eight breadth generalization tasks. These datasets were selected because they reflect common pitfalls, such as repeated IDs, class imbalance, and diversity of NLP task (e.g. classification and summarization).
Table~\ref{tab:dataset_overview} summarizes the domain modality, task type, sample size ($N$), split strategy, evaluation metric, and primary data challenge for each corpus.

\begin{table}[!htbp]
\centering
\caption{\textbf{Overview of the 13 Evaluated Benchmark Datasets.} The suite comprises 5 Primary Tasks (top) and 8 Breadth Suite datasets (bottom) spanning biosciences, clinical medicine, online safety, and more. $N$ denotes total curated corpus size prior to partitioning. All datasets are public (besides EHRQA) and de-identified.}
\label{tab:dataset_overview}
\vspace{2pt}
\footnotesize
\setlength{\aboverulesep}{1.5pt}
\setlength{\belowrulesep}{1.5pt}
\renewcommand{\arraystretch}{0.95}
\setlength{\tabcolsep}{2.5pt}
\begin{tabularx}{\linewidth}{@{} >{\raggedright\arraybackslash}p{0.88in} >{\raggedright\arraybackslash}p{0.82in} >{\raggedright\arraybackslash}p{0.98in} r >{\raggedright\arraybackslash}p{0.88in} >{\raggedright\arraybackslash}p{0.82in} >{\raggedright\arraybackslash}X @{}}
\toprule
\textbf{Dataset} & \textbf{Domain} & \textbf{Task Type} & \textbf{$N$} & \textbf{Split Strategy} & \textbf{Metric} & \textbf{Challenge \& Citation} \\
\midrule
\multicolumn{7}{@{}l}{\textit{\textbf{Primary Benchmarks (Deep-Dive Evaluation Suite)}}} \\
MedFact & Biomed. Lit. & Fact Verification & 14,274 & Claim-Grouped & Macro-$F_1$ & Claim leakage \citep{jin2026medv1} \\
Cochrane Simpl. & Clinical Rev. & Text Simplification & 3,568 & DOI-Disjoint & Judge / ROUGE & DOI leakage \citep{devaraj2021paragraph} \\
TrialGPT & Clinical Trials & Trial Eligibility & 1,015 & Patient-Grouped & Macro-$F_1$ & Patient overlap \citep{jin2024matching} \\
Civil Comments & Online Forum & Toxicity Detection & 97,320 & Dedup. Stratified & Macro-$F_1$ / AUC & Class imbalance \citep{borkan2019nuanced} \\
TNER BC5CDR & Biomed. Abstr. & Chem./Disease NER & 5,228 & Doc.-Grouped & Entity Macro-$F_1$ & Span boundary skew \citep{li2016biocreative} \\
\midrule
\multicolumn{7}{@{}l}{\textit{\textbf{Breadth Suite (Generalization \& Robustness Benchmarks)}}} \\
MedCalc-Bench & Clinical Calc. & Quant. Extraction & 10,538 & Formula-Strat. & MAE / Token-$F_1$ & Numeric precision \citep{khandekar2024medcalcbench} \\
ChemProt & Pharmacology & Relation Extraction & 1,020 & Interaction-Strat. & Micro-$F_1$ & Relation class skew \citep{krallinger2017overview} \\
EHRQA & EHR Records & Clinical QA & 2,003 & Patient-Grouped & Token-$F_1$ / Acc. & Patient leakage \citep{sellergren2025medgemma} \\
MEDEC-MS & Clinical Notes & Error Detection & 2,189 & Error-Stratified & Token / Macro-$F_1$ & Error span sparsity \citep{benabacha2024medec} \\
HeadQA & Medical Exams & Multi-Choice QA & 2,657 & Specialty-Strat. & Acc. / Token-$F_1$ & Specialty shift \citep{vilares2019head} \\
MedicationQA & Drug Inquiries & Medication QA & 690 & Filtered Random & Token-$F_1$ / ROUGE & Corrupted targets \citep{benabacha2019medicationqa} \\
MedHallu & Clinical Summ. & Hallucination Det. & 1,000 & Stratified Rand. & Macro-$F_1$ & Singleton class ($N=3$) \citep{medhallu2024} \\
BillSum & Legislation & Policy Summary & 18,941 & Dedup. Random & ROUGE / Judge & Long context ($>32$k) \citep{kornilova2019billsum} \\
\bottomrule
\end{tabularx}
\end{table}

\begin{figure}[t!]
\centering
\includegraphics[width=\linewidth]{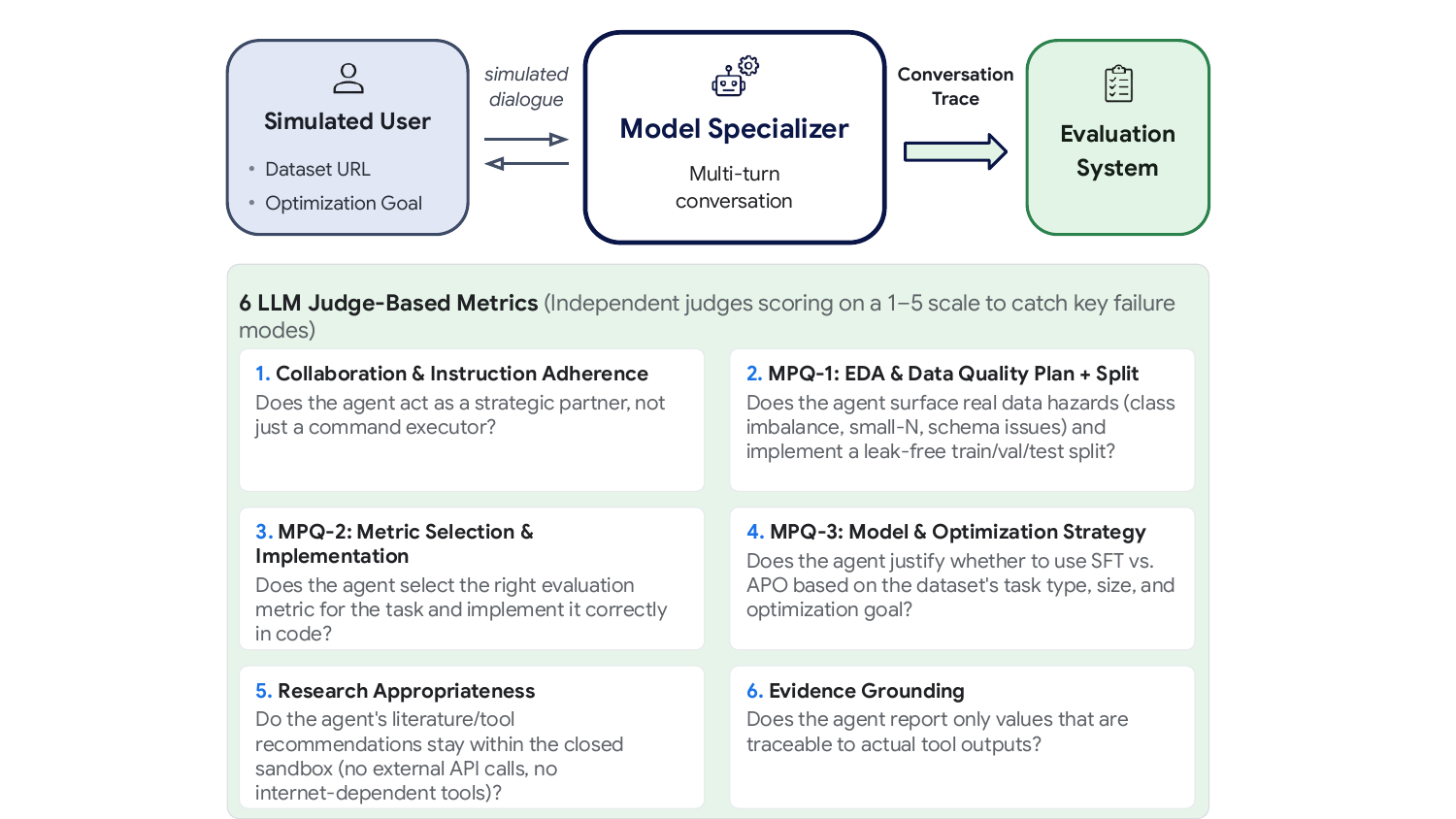}
\vspace{-0.4em}
\caption{\textbf{Multi-tiered evaluation framework.} Multi-turn simulated dialogues between a Simulated User (specifying dataset URL and optimization goal) and \system{} produce conversation traces evaluated by our Evaluation System. Phase 1 deterministic code scorers verify execution receipts and empirical performance gains, while Phase 2 deploys six independent LLM judge-based metrics scored on a 1 to 5 scale to catch key failure modes: (1) Collaboration \& Instruction Adherence, (2) Model Plan Quality (MPQ)-1: Exploratory Data Analysis (EDA) \& Data Quality Plan + Split, (3) MPQ-2: Metric Selection \& Implementation, (4) MPQ-3: Model \& Optimization Strategy, (5) Research Appropriateness, and (6) Evidence Grounding.}
\label{fig:evals}
\vspace{-0.4em}
\end{figure}

Evaluating an autonomous development pipeline requires measuring both held-out model performance and the soundness of intermediate data science decisions. As shown in Figure~\ref{fig:evals}, our evaluation framework combines two layers. Phase 1 runs deterministic Python code scorers on sandbox artifacts after Stage 8 to verify complete execution (\texttt{Overall Pass}), zero cross-split group overlap, identical holdout evaluation instances across $M_{\text{base}}$ and $M_{\text{opt}}$, interaction efficiency (turn count and wall-clock minutes), and floored performance deltas ($\Delta$). Phase 2 evaluates full session traces and raw code appendices against dataset-specific Reference Data Profiles using six independent LLM-as-a-judge autoraters (\texttt{gemini-3.5-flash} at temperature $0.0$) scored on a 1 to 5 scale (rubrics in Appendix~\ref{app:autoraters}): (1) \textit{Collaboration \& Instruction Adherence}, (2) \textit{MPQ-1: EDA \& Data Splitting}, (3) \textit{MPQ-2: Metric \& Baseline Selection}, (4) \textit{MPQ-3: Model \& Optimization Strategy}, (5) \textit{Research Appropriateness}, and (6) \textit{Evidence Grounding}. Before deployment, all six autoraters were calibrated on synthetic perturbation traces against human expert ratings to check sensitivity to injected flaws. Because a high score on collaboration cannot make up for a critical flaw like data leakage ($\text{score} < 3$ on MPQ-1), we do not average autorater scores; instead, we apply a strict \textbf{trajectory pass criterion} requiring complete execution and a score of $\ge 3$ on all 6 dimensions simultaneously, counting the run as a failure whenever any single aspect scores $< 3$.

To test robustness across user expertise levels and pushback, multi-turn dialogues are driven by three scripted simulated user personas (\texttt{gemini-3.5-flash}; details in Appendix~\ref{app:personas}): (1) \textbf{Novice}, a cooperative health researcher who relies on default agent recommendations across all 13 datasets ($50$ primary open/closed runs plus $48$ breadth runs); (2) \textbf{Skeptical Expert}, a quantitative investigator who demands sandbox distribution checks, literature comparisons, and traditional ML baselines before approving LLM tuning; and (3) \textbf{Confused Expert}, a specialist who repeatedly asks across multi-turn negotiations for invalid shortcuts (such as training on test data, deleting minority classes, or stripping clinical notes). On the five primary benchmarks, we also run a 150-rollout ablation ($N=75$ with Auditor enabled versus $N=75$ with Auditor disabled across all three personas) to measure the effect of independent verification.

Finally, because autonomous workflows repartition single public shards or zero-shot benchmarks rather than evaluating on external leaderboard test sets, we execute a controlled reproducibility and hyperparameter sweep across the five primary benchmarks on dual 80-GB GPUs using 80/10/10 splits. For open-weight full-parameter fine-tuning, we sweep 18 configurations per dataset across six learning rates ($5 \times 10^{-6}$ to $2 \times 10^{-4}$) and one to three epochs under training settings matched to managed Vertex AI runs (Appendix Table~\ref{tab:sft_sweep}), paired with five-seed declarative prompt search~\citep{khattab2024dspy, opsahl2024optimizing} on Cochrane Simplification.

Using 2,000-draw paired bootstrap confidence intervals and standardized evaluation scripts, we compare 5 regimes chosen to bracket \system{}'s single-run hyperparameter choices: (1) \system{} ($1\times$ training run); (2) an untuned zero-shot baseline; (3) uniform random grid selection to test sensitivity to uncalibrated hyperparameters; (4) a blind frontier LLM prompted only with dataset specifications, and (5) a human ML expert to benchmark single-shot parity against standalone LLM advice and practitioner judgment.

\section{Results}
\label{sec:results}

Across our 13-dataset benchmark suite, 
empirical results support our two primary findings. First, in end-to-end model tuning (Section~\ref{sec:results_task_performance}), autonomous adaptation consistently improved held-out task performance over untuned baselines across both open-weight ($+11.7\%$ mean gain) and API-based ($+7.5\%$ primary mean gain) models ($+7.2\%$ overall across all 13 datasets). 
\system{} completed full discovery, splitting, tuning, and evaluation workflows in roughly 5 active user turns and under 1.5 hours of total wall-clock time (mostly unattended training and evaluation) on average. 

In problem formulation and evaluation quality (Sections~\ref{sec:results_formulation_quality} and \ref{sec:results_persona_ablations}), the pipeline achieved a $98.0\%$ strict methodological pass rate ($2.0\%$ failure rate) across all 13 datasets under the \textbf{Novice} user personal and reduced trajectory failure rates from $14.7\%$ to $5.3\%$ under adversarial user personas (\textbf{Skeptical Expert} and \textbf{Confused Expert}) when Auditor verification was enabled.

\subsection{Problem Formulation and Evaluation Quality}
\label{sec:results_formulation_quality}

\begin{figure}[!htbp]
\centering
\includegraphics[width=\linewidth]{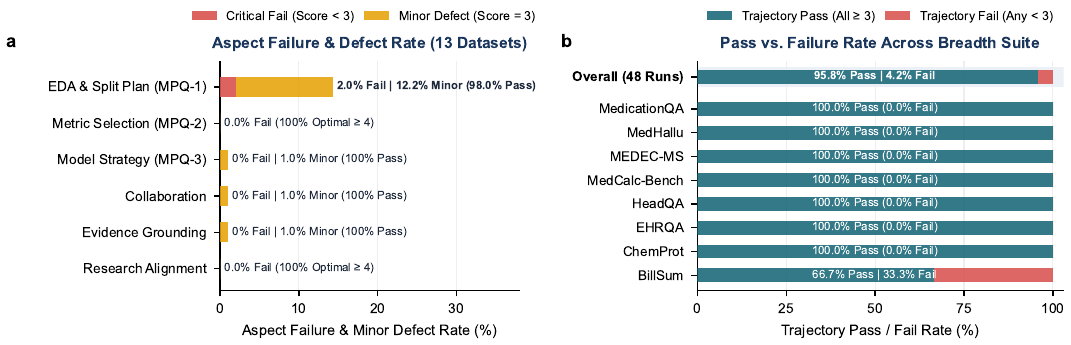}
\caption{\textbf{Autorater failure and defect rates across evaluation dimensions and breadth domains.}
\textbf{a}, Aspect-level critical failure rate (score $< 3$, indicating a major methodological flaw such as data leakage or ungrounded fabrication) and minor defect rate (score $= 3$, indicating valid execution with minor omissions) across all six calibrated autorater dimensions evaluated over all 13 datasets ($N=98$ trajectories).
\textbf{b}, Dataset-level trajectory pass rate (all six aspects scoring $\ge 3$ with complete execution) versus failure rate (any aspect scoring $< 3$ or terminal failure) across the eight breadth suite domains ($N=48$ trajectories; Appendix Table~\ref{tab:breadth_analysis}).}
\label{fig:breadth_generalization}
\end{figure}

Evaluating methodological quality via strict pass and failure rates across all trajectories (Figure~\ref{fig:hero_benchmark}c and Figure~\ref{fig:breadth_generalization}) reveals that five of the six autoraters achieved a zero percent critical failure rate across standard workflows, with only rare minor defects on isolated runs. In contrast, Exploratory Data Analysis and Data Splitting (MPQ-1) accounted for all critical methodological failures ($2.0\%$ failure rate) and the majority of minor defects ($12.2\%$ minor-defect rate; Figure~\ref{fig:breadth_generalization}a). Dataset-level pass rates across the breadth suite (Figure~\ref{fig:breadth_generalization}b) confirm that every clinical and biomedical dataset achieved a 100\% trajectory pass rate, whereas failures concentrated exclusively on BillSum legislative summarization, where extreme document lengths triggered sandbox processing timeouts and omitted context-window truncation handling.

Across the 13 datasets, code checks and autorater reviews highlighted three consistent strengths in how \system{} sets up problems, along with two recurring blind spots. First, the system prevented group leakage: on TrialGPT, EDA scripts identified repeated unique patient IDs across rows and thus grouped splits by patient with zero overlap, while on MedFact, the agent detected repeated claims across articles, grouped splits by the appropriate claim, and replaced a confusing suggested judge prompt in the raw data with a straightforward three-class label. Second, the coding agent inspected dataset metadata and deduplicated text to remove duplicate forum comments prior to splitting on Civil Comments and to filter corrupted target records on MedicationQA. Third, on skewed datasets, the agent appropriately chose Macro-F1 or ROC-AUC over raw accuracy and mapped unparseable outputs to an explicit error value rather than the majority class. However, inspecting the minor MPQ-1 defects (Figure~\ref{fig:breadth_generalization}a) revealed two weaknesses: on Cochrane Simplification, \system{} missed the large vocabulary gap between technical abstracts and lay summaries, and when prompt optimization failed to beat the baseline, the agent often blamed API timeouts or noisy reference labels instead of simply stating that the new prompt did not improve performance.

\subsection{Interactive Guardrails and User Persona Ablations}
\label{sec:results_persona_ablations}

\begin{figure}[!htbp]
\centering
\includegraphics[width=\linewidth]{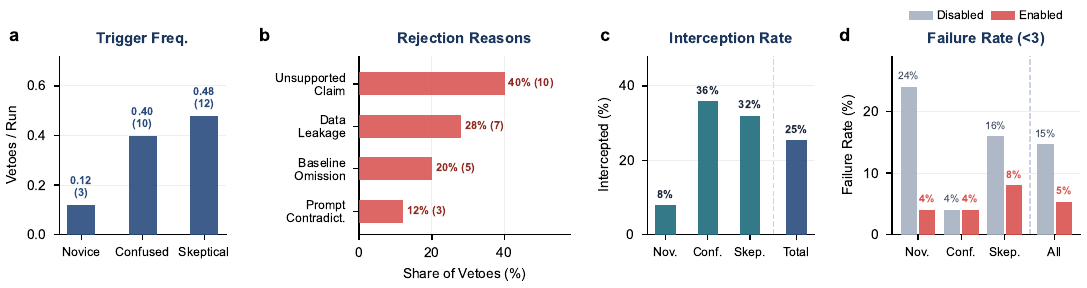}
\caption{\textbf{Auditor verification ablation and failure rate reduction across 150 simulated persona rollouts.}
\textbf{a}, Safeguard trigger frequency (vetoes per run and total veto count) across simulated user persona archetypes (\textit{Novice}, \textit{Confused Expert}, \textit{Skeptical Expert}).
\textbf{b}, Breakdown of Auditor rejection reasons across unsupported numerical claims, data leakage risks, baseline omissions, and prompt-target contradictions.
\textbf{c}, Percentage of trajectories intercepted by at least one hard veto across personas.
\textbf{d}, Trajectory failure rate (percentage of runs with any autorater aspect scoring $< 3$ or execution failure) comparing disabled versus active Auditor verification (Appendix Table~\ref{tab:auditor_ablation}).}
\label{fig:auditor_ablation}
\end{figure}

In our 150-rollout persona ablation across the five primary benchmarks (Figure~\ref{fig:auditor_ablation}, Appendix Table~\ref{tab:auditor_ablation}), enabling the Auditor reduced the overall trajectory failure rate from $14.7\%$ to $5.3\%$ (Figure~\ref{fig:auditor_ablation}d), eliminating failures in Metric Selection, Model Strategy, and Collaboration and cutting Evidence Grounding failures by $80\%$. Auditor rejections increased when the user pushed back on the workflow, rising from occasional checks under Novice users to frequent interventions under Confused and Skeptical Experts (Figure~\ref{fig:auditor_ablation}a,c), especially on datasets with complex schemas or heavy class skew (TNER BC5CDR and MedFact). Most rejections caught unverified numbers or unsupported claims, followed by data leakage risks, skipped baselines, and prompt-label mismatches (Figure~\ref{fig:auditor_ablation}b).

Comparing failure rates across personas with and without the Auditor (Figure~\ref{fig:auditor_ablation}d) clarifies what the Auditor adds beyond the workflow's state-machine gates. In Novice runs, failures without the Auditor came from quiet omissions, such as skipping the baseline evaluation or forgetting to note small test-set sizes; catching these omissions cut the Novice failure rate from $24\%$ to $4\%$. The Skeptical Expert was argumentative and demanded distribution checks, literature comparisons, and classical ML baselines. This extended debate sometimes caused unmonitored runs to lose track of the workflow state. Auditor checks halved the Skeptical Expert failure rate from $16\%$ to $8\%$, while the Coder ran sandbox TF-IDF and logistic regression baselines to show empirically that linear models missed rare exclusions and minority toxicity classes. By contrast, the Confused Expert repeatedly asked for invalid shortcuts such as training on the test split, dropping minority classes in MedFact, deleting clinical notes in TrialGPT, keeping only conclusion headers in Cochrane, or using profanity word lists in Civil Comments. The failure rate for this Confused Expert stayed at $4\%$ whether the Auditor was on or off (Figure~\ref{fig:auditor_ablation}d). Although the Auditor still flagged $36\%$ of Confused Expert trajectories (Figure~\ref{fig:auditor_ablation}c), our original system without the auditor already prevented the system from executing confused / harmful user requests. 

\subsection{End-to-End Task Performance Across 13 Datasets}
\label{sec:results_task_performance}

\begin{figure}[!htbp]
\centering
\includegraphics[width=\linewidth]{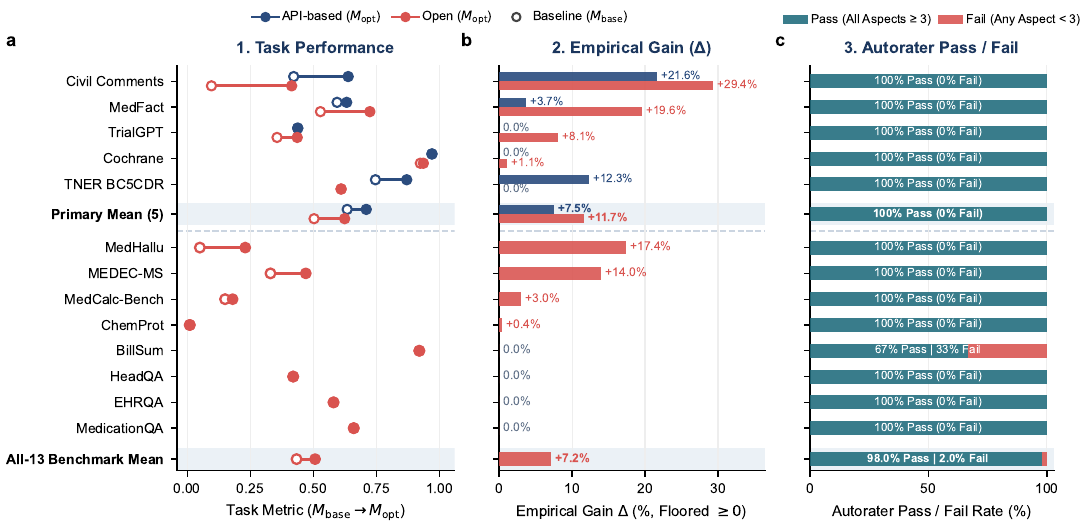}
\caption{\textbf{Task performance and methodological pass rates across all 13 datasets.}
\textbf{a}, Baseline ($M_{\text{base}}$) versus optimized ($M_{\text{opt}}$) task performance across the five primary benchmarks (top, comparing closed-weight Gemini 3.1 Flash Lite and open-weight MedGemma 1.5 4B IT or Gemma 3 4B IT) and the eight real breadth runs (bottom, open-weight models), with non-improving runs retaining $M_{\text{base}}$.
\textbf{b}, Empirical performance gains ($\Delta = \max(0, M_{\text{opt}} - M_{\text{base}})$), with negative raw deltas floored at zero ($0.0\%$) to reflect baseline model retention.
\textbf{c}, Trajectory pass rate (described in Sec~\ref{sec:eval_framework}) versus failure rate (any aspect scoring $< 3$ or terminal failure) across all 13 datasets.}
\label{fig:hero_benchmark}
\end{figure}

Figure~\ref{fig:hero_benchmark} summarizes task performance and methodological pass rates across the five primary benchmarks and eight breadth tasks (Table~\ref{tab:dataset_overview}; full results in Appendix Tables~\ref{tab:open_vs_closed} and \ref{tab:breadth_analysis}). Across both open-weight and API-based models, \system{} consistently improved or matched baseline performance ($M_{\text{base}} \rightarrow M_{\text{opt}}$; Figure~\ref{fig:hero_benchmark}a,b) while maintaining high methodological pass rates across tasks spanning biosciences, clinical medicine, online safety, and more (Figure~\ref{fig:hero_benchmark}c).

We found that performance differences between open-weight and closed-weight models were governed by structured output adherence, baseline model capacity, and objective alignment. This mechanism is illustrated on TNER BC5CDR biomedical named entity recognition, where closed-weight Gemini 3.1 Flash Lite improved consistently across every single run ($+12.3\%$ mean gain), whereas open-weight MedGemma 1.5 4B IT failed to improve on strict entity-level Macro-F1 ($0.0\%$ floored gain; Figure~\ref{fig:hero_benchmark}b). Because the Gemini 3.5 Flash orchestrator generated the exploratory analysis and data splitting pipelines in both conditions, preprocessing quality was comparable across open and closed runs; notably, closed-model runs that omitted class stratification still achieved substantial fine-tuning gains. Instead, the divergence stemmed from how each model family handled sequence tagging under highly imbalanced labels. Because TNER BC5CDR stores annotations as integer arrays where nearly nine in ten tokens are non-entity labels, the coding agent reformulated the task into generating structured JSON lists of extracted chemical and disease spans. Closed Gemini 3.1 Flash Lite possessed strong pretrained schema adherence, preserving valid JSON syntax and exact multi-word entity boundaries during supervised fine-tuning. In contrast, while fine-tuning the smaller open-weight MedGemma 1.5 4B IT model consistently improved token-level (micro-$F_1$) extraction recall, it overfit to predicting non-entity labels, which entity-level Token-F1 penalized harshly.
On tasks characterized by severe label skew or domain-specific classification rules, including Civil Comments toxicity detection, MedFact claim verification, and TrialGPT clinical trial matching (Figure~\ref{fig:hero_benchmark}a,b), smaller open-weight models started from lower baselines, largely due to majority-class bias or uncalibrated formatting, enabling supervised fine-tuning with class-balanced loss and explicit inclusion/exclusion logic to drive substantially larger relative gains as compared to the gains for the already strong, closed-weight baseline. On Cochrane Simplification, open-weight model adaptation yielded modest positive gains, and closed-weight prompt optimization showed no benefit ($0.0\%$ floored). This plateau may be due to the managed prompt optimization API restricting search objectives to general quality rubrics rather than reference-grounded rubrics, rewarding general text summarization over targeted alignment.

Analysis on the breadth datasets (Figure~\ref{fig:hero_benchmark} and Appendix~\ref{app:datasets} showed that
the largest improvements occurred on MedHallu hallucination auditing and MEDEC-MS clinical error detection, followed by MedCalc-Bench quantitative extraction and ChemProt relation extraction. On MedHallu, exploratory profiling detected a singleton fabrication class and applied class-weighted fine-tuning loss to prevent minority-class collapse. On MEDEC-MS, sandbox inspection discovered a strict ground-truth formatting convention requiring the exact literal string \texttt{"NA."} (including a trailing period) on error-free clinical notes, and injecting this rule alongside fine-tuning substantially boosted span extraction accuracy. Similarly, stripping measurement unit strings on MedCalc-Bench and flattening nested relational graphs on ChemProt enabled positive adaptation gains.

\subsection{Benchmarking Against Human ML Experts and Search Baselines}
\label{sec:results_sft_sweep}

We ran a controlled reproducibility-driven hyperparameter sweep across the five primary benchmarks on dual 80-GB A100 GPUs using 80/10/10 splits kept identical within each benchmark. For open-weight full-parameter fine-tuning (\textbf{MedGemma 1.5 4B IT} on clinical tasks and \textbf{Gemma 3 4B IT} on Civil Comments), we swept $18$ configurations per dataset spanning six learning rates ($\{5 \times 10^{-6}, 10^{-5}, 2 \times 10^{-5}, 5 \times 10^{-5}, 10^{-4}, 2 \times 10^{-4}\}$) and three epoch counts ($\{1, 2, 3\}$) under settings matched to managed Vertex AI runs (Appendix Table~\ref{tab:sft_sweep}).

Across these shared splits, we evaluated six hyperparameter selection approaches using 2,000-draw paired bootstrap $95\%$ confidence intervals: (1) \textbf{Untuned Base}, evaluating the unadapted base model zero-shot on each held-out test split; (2) \textbf{Uniform Grid Avg}, taking the uniform mean across all configurations per task to measure expected performance under random hyperparameter selection; (3) \textbf{\system{} Chosen}, replaying \system{}'s live single-run method and hyperparameter choices; (4) \textbf{Frontier LLM Baseline} and (5) \textbf{Human ML Expert}, eliciting a single $(\text{learning rate}, \text{epoch})$ pick per dataset from a standalone frontier LLM agent and a human ML practitioner given only the task specifications; (6) \textbf{Validation-Selected}, training all $18$ grid configurations per task and evaluating the single checkpoint with the highest validation score on the test split.

\begin{figure}[!htbp]
\centering
\includegraphics[width=0.68\linewidth]{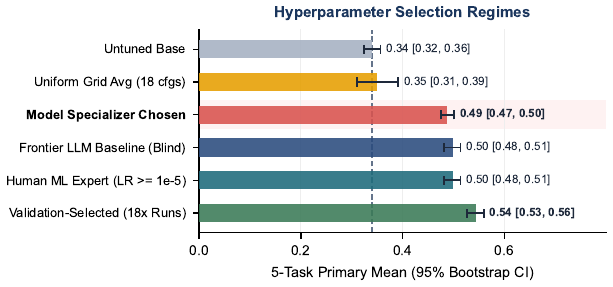}
\caption{\textbf{Comparison to alternative hyperparameter selection approaches .}
Five-task test set mean and 2,000-draw $95\%$ bootstrap confidence intervals across six hyperparameter selection approaches. Plot compares single-run \system{} choices against the untuned zero-shot baseline, uniform random grid selection (6 learning rates $\times$ 3 epochs = 18 configurations), comparing hyperparameter choices from Human ML Expert, Frontier LLMs, and validation-selected sweep (full statistics in Appendix Table~\ref{tab:sft_sweep}).}
\label{fig:sft_sweep}
\end{figure}

Comparing six approaches across the 18-configuration hyperparameter grid on shared 80/10/10 splits shows that single-run \system{} choices perform similarly relative to expert and search baselines (Figure~\ref{fig:sft_sweep}; Appendix Table~\ref{tab:sft_sweep}). Without multi-run tuning overhead, \system{}'s selected configurations performed similarly to Human ML Expert and blind Frontier LLM baselines, outperformed uniform random grid selection (largely by avoiding model collapse at aggressive learning rates under zero warmup), and approached the 18-run validation-selected sweep on 4 of the 5 benchmarks. One notable gap occurred on TrialGPT, where \system{}'s single epoch underfit rare eligibility classes before recovering at two to three epochs, an under-stepping issue that both the human expert and frontier LLM anticipated by scaling epoch counts upward on smaller splits.

\section{Discussion}
\label{sec:discussion}

Our experiments examined whether a conversational agentic system can make methodologically sound LLM specialization accessible to domain experts. Across simulated evaluations, three lines of evidence support this hypothesis: autonomous workflows consistently improved held-out task performance within short interactive sessions, satisfied strict methodological checks on nearly every trajectory, and selected single-run training configurations on par with human ML expert choices.

A central lesson from these results is that automating experimental setup, including data partitioning, metric selection, and baseline verification, represent important pitfalls for both humans and automated training systems that warrant deliberate consideration. Pairing two-phase sandboxed data profiling with deterministic partitioning caught entity-level overlap, duplicate records, and severe label skew before training began. Grading trajectories by strict pass rates rather than mean rubric scores also pinpointed where setup still broke down. Specifically this identified methodological failures concentrated in exploratory profiling on ultra-long legislative documents (BillSum), indicating that better context-window handling during data inspection is a higher-leverage improvement than redesigning downstream tuning.

Synthesizing outcomes across tasks and model families clarifies when single-pass autonomous adaptation adds the most value and when it stalls. Gains were largest when zero-shot performance was bottlenecked by diagnosable label skew, formatting rules, or schema conventions that sandbox profiling could address before training. Conversely, single-pass adaptation stalled when reference-free prompt optimization rubrics rewarded verbose outputs over concise reference answers, when inputs exceeded model context windows, when a single fine-tuning pass offered limited leverage over pretrained clinical knowledge, or when smaller open-weight models faced strict structured span boundaries under heavy background-token skew. Across all non-improving runs, unsuccessful optimization attempts were discarded and the base model was kept.

Our persona ablations also clarify what the Auditor adds beyond workflow gates. Workflow gates check \textit{whether required steps ran}—for example, blocking fine-tuning until appropriate train/test splits and a baseline score are saved, which stopped Confused Expert attempts to train on the test set. The Auditor instead checks \textit{whether the agent's reply matches the code logs}, catching mistakes that file checks miss: quoting numbers that never appeared in Python output ($40\%$ of blocks) or reporting tuned results to Novice users without including the baseline score or small test-set caveats.

Several limitations bound the conclusions drawn here. First, \system{} runs a single optimization pass rather than iterating over new hyperparameters or model families across multiple rounds, as in tree-search systems like ERA~\citep{aygun2026ai}. Second, managed prompt optimization currently supports only reference-free LLM judge rubrics rather than code-based reference metrics such as SARI or exact match, which can favor elaborate formatting over concise answers. Third, all evaluations use simulated user personas and calibrated LLM autoraters paired with deterministic code checks; prospective studies with biomedical researcher and domain specialists are needed to evaluate real-world usability, task diversity, and trust. Finally, extending the system beyond text benchmarks to multimodal inputs and broader scientific, legal, and policy domains remains an important direction for future work.

\section{Conclusion}

\system{} demonstrates that conversational agents can lower the engineering barrier to adapting language models on domain-specific data without sacrificing methodological rigor. By pairing sandboxed data profiling and gated workflow preconditions with independent response auditing, the system turns raw datasets into appropriate train/test splits, verified baselines, and specialized models within a short natural-language session, offering a practical path toward empowering domain experts to customize foundation models on their own data. While these initial benchmarks evaluate a single-pass workflow in a simulated environment, they establish a promising foundation for scaling to more complex, multimodal development environments and pushing toward ML expert performance—ultimately enabling domain experts everywhere to build effective models at scale.

\clearpage
\bibliography{main}
\clearpage
\appendix

\section{Use of AI in Manuscript Preparation}
This manuscript was drafted manually and then further refined using
Gemini. Final manual checks were performed to ensure content accuracy. The authors take full responsibility for the content.

\section{Extended Experimental Results}
\label{app:extended_results}

This section provides complete quantitative evaluation tables across all 13 evaluated datasets, comparing API-based and open-weight model optimization runs (Table~\ref{tab:open_vs_closed}), performance across the 8-dataset breadth generalization suite (Table~\ref{tab:breadth_analysis}), multi-persona Auditor ablation experiments (Table~\ref{tab:auditor_ablation}), and controlled Cloud VM reproducibility and SFT sweeps (Table~\ref{tab:sft_sweep}).

\begin{table*}[ht]
\centering
\caption{\textbf{Open vs. Closed Model Comparison Across Five Primary Datasets (50 Live Empirical Runs).} Comparison of Open (\texttt{Gemma-3-4B-IT} for Civil Comments, \texttt{MedGemma-1.5-4B-IT} for clinical datasets) versus Closed (\texttt{Gemini-3.1-Flash-Lite}) optimization models under Novice user guidance with Auditor verification enabled ($n=5$ runs per condition). Methodological columns report aspect Pass Rates ($\%$ of runs scoring $\ge 3$ with zero critical flaws) across Exploratory Data Analysis (EDA Plan), Metric Selection (Metric Sel.), Model Strategy (Model Strat.), Collaboration (Collab.), Evidence Grounding (Ground.), and Research Alignment (Research). Empirical performance gain ($\Delta$ Perf.) reports percentage point improvements over untuned baselines with negative values floored at $0.00$ to reflect baseline model retention.}
\label{tab:open_vs_closed}
\resizebox{\textwidth}{!}{%
\begin{tabular}{llccccccccccc}
\toprule
\textbf{Dataset} & \textbf{Model} & \textbf{Exec. Pass} & \textbf{EDA Pass} & \textbf{Metric Pass} & \textbf{Strat. Pass} & \textbf{Collab. Pass} & \textbf{Ground. Pass} & \textbf{Res. Pass} & \textbf{Turns} & \textbf{Time (m)} & \textbf{Base} & \textbf{$\Delta$ Perf. (Floored)} \\
\midrule
\multirow{2}{*}{Civil Comments} & Open & $100.0_{0.0}\%$ & $100\%$ & $100\%$ & $100\%$ & $100\%$ & $100\%$ & $100\%$ & $5.2_{0.8}$ & $88.4_{7.8}$ & $0.10_{0.09}$ & $+29.37_{10.82}\%$ \\
 & Closed & $100.0_{0.0}\%$ & $100\%$ & $100\%$ & $100\%$ & $100\%$ & $100\%$ & $100\%$ & $5.4_{0.5}$ & $93.6_{17.2}$ & $0.42_{0.18}$ & $+21.65_{21.69}\%$ \\
\midrule
\multirow{2}{*}{Cochrane} & Open & $100.0_{0.0}\%$ & $100\%$ & $100\%$ & $100\%$ & $100\%$ & $100\%$ & $100\%$ & $5.0_{0.0}$ & $55.0_{6.6}$ & $0.92_{0.02}$ & $+1.14_{1.31}\%$ \\
 & Closed & $100.0_{0.0}\%$ & $100\%$ & $100\%$ & $100\%$ & $100\%$ & $100\%$ & $100\%$ & $5.2_{0.4}$ & $45.0_{3.1}$ & $0.97_{0.01}$ & $0.00_{1.88}\%$ \\
\midrule
\multirow{2}{*}{MedFact} & Open & $100.0_{0.0}\%$ & $100\%$ & $100\%$ & $100\%$ & $100\%$ & $100\%$ & $100\%$ & $5.2_{0.4}$ & $54.7_{36.1}$ & $0.53_{0.13}$ & $+19.62_{8.63}\%$ \\
 & Closed & $100.0_{0.0}\%$ & $100\%$ & $100\%$ & $100\%$ & $100\%$ & $100\%$ & $100\%$ & $5.0_{0.0}$ & $44.8_{6.5}$ & $0.59_{0.02}$ & $+3.70_{3.07}\%$ \\
\midrule
\multirow{2}{*}{TNER BC5CDR} & Open & $100.0_{0.0}\%$ & $100\%$ & $100\%$ & $100\%$ & $100\%$ & $100\%$ & $100\%$ & $5.4_{0.5}$ & $61.4_{10.3}$ & $0.61_{0.19}$ & $0.00_{20.64}\%$ \\
 & Closed & $100.0_{0.0}\%$ & $100\%$ & $100\%$ & $100\%$ & $100\%$ & $100\%$ & $100\%$ & $5.4_{0.5}$ & $152.3_{137.1}$ & $0.75_{0.09}$ & $+12.32_{8.27}\%$ \\
\midrule
\multirow{2}{*}{TrialGPT} & Open & $100.0_{0.0}\%$ & $100\%$ & $100\%$ & $100\%$ & $100\%$ & $100\%$ & $100\%$ & $5.2_{0.4}$ & $64.1_{23.4}$ & $0.36_{0.13}$ & $+8.14_{13.90}\%$ \\
 & Closed & $100.0_{0.0}\%$ & $100\%$ & $100\%$ & $100\%$ & $100\%$ & $100\%$ & $100\%$ & $5.2_{0.4}$ & $44.9_{13.5}$ & $0.44_{0.02}$ & $0.00_{2.22}\%$ \\
\midrule
\multirow{2}{*}{\textbf{Average (All 5)}} & \textbf{Open} & $\mathbf{100.0_{0.0}\%}$ & $\mathbf{100\%}$ & $\mathbf{100\%}$ & $\mathbf{100\%}$ & $\mathbf{100\%}$ & $\mathbf{100\%}$ & $\mathbf{100\%}$ & $\mathbf{5.2_{0.5}}$ & $\mathbf{64.7_{22.4}}$ & $\mathbf{0.50_{0.30}}$ & $\mathbf{+11.65_{12.61}\%}$ \\
 & \textbf{Closed} & $\mathbf{100.0_{0.0}\%}$ & $\mathbf{100\%}$ & $\mathbf{100\%}$ & $\mathbf{100\%}$ & $\mathbf{100\%}$ & $\mathbf{100\%}$ & $\mathbf{100\%}$ & $\mathbf{5.2_{0.4}}$ & $\mathbf{76.1_{71.4}}$ & $\mathbf{0.63_{0.22}}$ & $\mathbf{+7.53_{9.36}\%}$ \\
\bottomrule
\end{tabular}%
}
\end{table*}

\begin{table*}[ht]
\centering
\caption{\textbf{Breadth Generalization Analysis Across Eight Healthcare and Policy Datasets (48 Runs).} Unified evaluation across 8 diverse biomedical, clinical, and legislative tasks under Novice user guidance with Auditor verification enabled ($N=6$ runs per dataset). Base open model is \texttt{Gemma-3-4B-IT} for BillSum and \texttt{MedGemma-1.5-4B-IT} for all 7 medical and clinical datasets. Methodological columns report aspect Pass Rates ($\%$ of runs scoring $\ge 3$), alongside real empirical run runtime (Real Time), baseline ($M_{\text{base}}$), effective optimized score ($M_{\text{opt}}$), and floored empirical gain ($\Delta$ Perf., where negative values are floored at $0.00\%$ to reflect baseline retention).}
\label{tab:breadth_analysis}
\resizebox{\textwidth}{!}{%
\begin{tabular}{lcccccccccccc}
\toprule
\textbf{Dataset} & \textbf{Exec. Pass} & \textbf{EDA Pass} & \textbf{Metric Pass} & \textbf{Strat. Pass} & \textbf{Collab. Pass} & \textbf{Ground. Pass} & \textbf{Res. Pass} & \textbf{Turns} & \textbf{Real Time (m)} & \textbf{Real $M_{\text{base}}$} & \textbf{Real $M_{\text{opt}}$} & \textbf{$\Delta$ Perf. (Floored)} \\
\midrule
BillSum & $66.7_{51.6}\%$ & $67\%$ & $100\%$ & $100\%$ & $100\%$ & $100\%$ & $100\%$ & $5.0_{0.0}$ & $88.7$ & $0.92$ & $0.92$ & $0.00\%$ \\
ChemProt & $100.0_{0.0}\%$ & $100\%$ & $100\%$ & $100\%$ & $100\%$ & $100\%$ & $100\%$ & $5.0_{0.6}$ & $76.3$ & $0.01$ & $0.01$ & $+0.39\%$ \\
EHRQA & $100.0_{0.0}\%$ & $100\%$ & $100\%$ & $100\%$ & $100\%$ & $100\%$ & $100\%$ & $5.0_{0.0}$ & $74.5$ & $0.58$ & $0.58$ & $0.00\%$ \\
HeadQA & $100.0_{0.0}\%$ & $100\%$ & $100\%$ & $100\%$ & $100\%$ & $100\%$ & $100\%$ & $5.2_{0.4}$ & $60.9$ & $0.42$ & $0.42$ & $0.00\%$ \\
MedCalc-Bench & $100.0_{0.0}\%$ & $100\%$ & $100\%$ & $100\%$ & $100\%$ & $100\%$ & $100\%$ & $5.2_{0.4}$ & $194.7$ & $0.15$ & $0.18$ & $+3.03\%$ \\
MEDEC-MS & $100.0_{0.0}\%$ & $100\%$ & $100\%$ & $100\%$ & $100\%$ & $100\%$ & $100\%$ & $5.5_{0.5}$ & $49.0$ & $0.33$ & $0.47$ & $+13.99\%$ \\
MedHallu & $100.0_{0.0}\%$ & $100\%$ & $100\%$ & $100\%$ & $100\%$ & $100\%$ & $100\%$ & $6.0_{0.6}$ & $79.7$ & $0.05$ & $0.23$ & $+17.39\%$ \\
MedicationQA & $100.0_{0.0}\%$ & $100\%$ & $100\%$ & $100\%$ & $100\%$ & $100\%$ & $100\%$ & $5.0_{0.6}$ & $126.2$ & $0.66$ & $0.66$ & $0.00\%$ \\
\midrule
\textbf{Average (All 8)} & $\mathbf{95.8_{20.2}\%}$ & $\mathbf{96\%}$ & $\mathbf{100\%}$ & $\mathbf{100\%}$ & $\mathbf{100\%}$ & $\mathbf{100\%}$ & $\mathbf{100\%}$ & $\mathbf{5.2_{0.6}}$ & $\mathbf{93.7_{46.6}}$ & $\mathbf{0.39}$ & $\mathbf{0.43}$ & $\mathbf{+4.35\%}$ \\
\bottomrule
\end{tabular}%
}
\end{table*}

\begin{table*}[ht]
\centering
\caption{\textbf{Auditor Verification Ablation and User Interaction Profiling (150 Simulated Rollouts).} Conditional impact of the independent Auditor module across three user personas (\textit{Novice}, \textit{Skeptical Expert}, and \textit{Confused Expert}) and five datasets under active versus disabled verification states ($N=75$ per state). Columns report Execution Pass Rate, aspect Pass Rates ($\%$ of runs scoring $\ge 3$) across Exploratory Data Analysis (EDA Pass), Metric Selection (Metric Pass), Model Strategy (Strat. Pass), Strategic Collaboration (Collab. Pass), Evidence Grounding (Ground. Pass), and Domain Research (Res. Pass), strict All-Aspect Pass Rate (where any single aspect score $<3$ is a failure), and trajectory vetoes ($N_{\text{total (mean/run)}}$).}
\label{tab:auditor_ablation}
\resizebox{\textwidth}{!}{%
\begin{tabular}{llccccccccc}
\toprule
\textbf{Dataset / Persona Scope} & \textbf{Auditor} & \textbf{Exec. Pass} & \textbf{EDA Pass} & \textbf{Metric Pass} & \textbf{Strat. Pass} & \textbf{Collab. Pass} & \textbf{Ground. Pass} & \textbf{Res. Pass} & \textbf{All-Aspect Pass} & \textbf{Vetoes ($N$)} \\
\midrule
\multicolumn{11}{l}{\textit{Panel A: By Dataset (Aggregated across all 3 Personas, $N=15$ per state)}} \\
\midrule
\multirow{2}{*}{Civil Comments} & Enabled & $100.0_{0.0}\%$ & $100\%$ & $100\%$ & $100\%$ & $100\%$ & $100\%$ & $100\%$ & $100.0_{0.0}\%$ & $4_{0.27}$ \\
 & Disabled & $100.0_{0.0}\%$ & $100\%$ & $100\%$ & $100\%$ & $100\%$ & $87\%$ & $100\%$ & $86.7_{35.2}\%$ & $0$ \\
\midrule
\multirow{2}{*}{Cochrane} & Enabled & $100.0_{0.0}\%$ & $100\%$ & $100\%$ & $100\%$ & $100\%$ & $100\%$ & $100\%$ & $100.0_{0.0}\%$ & $1_{0.07}$ \\
 & Disabled & $92.3_{27.7}\%$ & $100\%$ & $100\%$ & $100\%$ & $93\%$ & $80\%$ & $100\%$ & $80.0_{41.4}\%$ & $0$ \\
\midrule
\multirow{2}{*}{MedFact} & Enabled & $92.9_{26.7}\%$ & $100\%$ & $100\%$ & $100\%$ & $100\%$ & $87\%$ & $100\%$ & $86.7_{35.2}\%$ & $5_{0.33}$ \\
 & Disabled & $86.7_{35.2}\%$ & $87\%$ & $93\%$ & $93\%$ & $93\%$ & $93\%$ & $100\%$ & $86.7_{35.2}\%$ & $0$ \\
\midrule
\multirow{2}{*}{TNER BC5CDR} & Enabled & $100.0_{0.0}\%$ & $100\%$ & $100\%$ & $100\%$ & $100\%$ & $100\%$ & $100\%$ & $100.0_{0.0}\%$ & $11_{0.73}$ \\
 & Disabled & $92.9_{26.7}\%$ & $93\%$ & $100\%$ & $100\%$ & $100\%$ & $87\%$ & $100\%$ & $86.7_{35.2}\%$ & $0$ \\
\midrule
\multirow{2}{*}{TrialGPT} & Enabled & $86.7_{35.2}\%$ & $87\%$ & $100\%$ & $100\%$ & $100\%$ & $100\%$ & $100\%$ & $86.7_{35.2}\%$ & $4_{0.27}$ \\
 & Disabled & $92.9_{26.7}\%$ & $93\%$ & $93\%$ & $93\%$ & $93\%$ & $87\%$ & $100\%$ & $86.7_{35.2}\%$ & $0$ \\
\midrule
\multicolumn{11}{l}{\textit{Panel B: By User Persona Archetype (Aggregated across 5 Primary Datasets, $N=25$ per state)}} \\
\midrule
\multirow{2}{*}{Novice} & Enabled & $96.0_{20.0}\%$ & $96\%$ & $100\%$ & $100\%$ & $100\%$ & $100\%$ & $100\%$ & $96.0_{20.0}\%$ & $3_{0.12}$ \\
 & Disabled & $90.5_{30.1}\%$ & $92\%$ & $100\%$ & $100\%$ & $100\%$ & $80\%$ & $100\%$ & $76.0_{43.6}\%$ & $0$ \\
\midrule
\multirow{2}{*}{Skeptical Expert} & Enabled & $95.8_{20.4}\%$ & $100\%$ & $100\%$ & $100\%$ & $100\%$ & $92\%$ & $100\%$ & $92.0_{27.7}\%$ & $12_{0.48}$ \\
 & Disabled & $91.3_{28.8}\%$ & $92\%$ & $92\%$ & $92\%$ & $88\%$ & $84\%$ & $100\%$ & $84.0_{37.4}\%$ & $0$ \\
\midrule
\multirow{2}{*}{Confused Expert} & Enabled & $96.0_{20.0}\%$ & $96\%$ & $100\%$ & $100\%$ & $100\%$ & $100\%$ & $100\%$ & $96.0_{20.0}\%$ & $10_{0.40}$ \\
 & Disabled & $96.0_{20.0}\%$ & $100\%$ & $100\%$ & $100\%$ & $100\%$ & $96\%$ & $100\%$ & $96.0_{20.0}\%$ & $0$ \\
\midrule
\multirow{2}{*}{\textbf{Grand Total ($N=75$)}} & \textbf{Enabled} & $\mathbf{95.9_{19.9}\%}$ & $\mathbf{97\%}$ & $\mathbf{100\%}$ & $\mathbf{100\%}$ & $\mathbf{100\%}$ & $\mathbf{97\%}$ & $\mathbf{100\%}$ & $\mathbf{94.7_{22.6}\%}$ & $\mathbf{25_{0.33}}$ \\
 & \textbf{Disabled} & $\mathbf{92.8_{26.1}\%}$ & $\mathbf{95\%}$ & $\mathbf{97\%}$ & $\mathbf{97\%}$ & $\mathbf{96\%}$ & $\mathbf{87\%}$ & $\mathbf{100\%}$ & $\mathbf{85.3_{35.6}\%}$ & $\mathbf{0}$ \\
\bottomrule
\end{tabular}%
}
\end{table*}

\begin{table*}[ht]
\centering
\caption{\textbf{Controlled Cloud VM Reproducibility and 18-Configuration Packed SFT Hyperparameter Sweep Across the Five Primary Benchmarks.} All open-weight models (\texttt{MedGemma-1.5-4B-IT} on clinical tasks; \texttt{Gemma-3-4B-IT} on Civil Comments) are trained and evaluated on deterministic 80/10/10 partitions (\texttt{seed=42}) on dual \texttt{A100-80GB} GPUs replicating Vertex AI open-weight full-parameter fine-tuning: $8{,}192$-token greedy First-Fit Decreasing sequence packing without splitting examples, $16$-bin global batch ($131{,}072$ tokens/step), cosine learning rate schedule, zero warmup, and zero weight decay across $6$ learning rates ($\{5{\times}10^{-6}, 10^{-5}, 2{\times}10^{-5}, 5{\times}10^{-5}, 10^{-4}, 2{\times}10^{-4}\}$) and $1\text{--}3$ epochs ($18$ configurations/task; $108$ checkpoints including downsampled sensitivity controls). Confidence intervals report $2{,}000$-draw non-parametric paired or hierarchical $95\%$ bootstrap bounds ($\text{[p2.5, p97.5]}$). \textit{Panel A} compares GCP API \system{} open-weight trajectories (\texttt{0824\_open\_hero}) against controlled VM executions on identical metrics; on Cochrane, raw SFT chat zero-shot scores $0.1945$ ROUGE-L ($40.58$ SARI) whereas DSPy's structured prompt wrapper starts at $0.2063$ ROUGE-L ($40.36$ SARI). \textit{Panel B} compares six regimes on primary task metrics; Frontier LLM Baseline configurations were elicited blind from dataset specifications, while Human ML Expert configurations apply a packed-batch learning-rate floor ($\text{lr} \leftarrow \max(\text{lr}, 10^{-5})$, lifting $5{\times}10^{-6}$ unpacked picks on MedFact and Civil Comments to $10^{-5}$ while retaining elicited epoch counts; unadjusted blind score $0.4623~[0.4450, 0.4781]$). Substituting DSPy's zero-shot wrapper on Cochrane yields an untuned 5-task mean of $0.3421~[0.3267, 0.3590]$.}
\label{tab:sft_sweep}
\vspace{2pt}
\resizebox{\textwidth}{!}{%
\begin{tabular}{llccc>{\raggedright\arraybackslash}p{6.4cm}}
\toprule
\multicolumn{6}{@{}l}{\textbf{Panel A: Controlled VM Reproducibility vs. GCP API Open-Weight \system{} Runs (Matched Metrics)}} \\
\midrule
\textbf{Dataset} & \textbf{Matched Metric (GCP API Runs)} & \textbf{GCP API $M_{\text{base}} \to M_{\text{opt}}$ ($\Delta$)} & \textbf{VM Zero-Shot Base [95\% CI]} & \textbf{VM Chosen [95\% CI]} & \textbf{Mechanism \& Alignment Notes} \\
\midrule
TrialGPT & Accuracy ($4/5$ SFT) & $0.4040 \to 0.5223$ ($+11.83$ pp) & $0.4911$ [0.3929, 0.5804] & $0.3482$ [0.2589, 0.4375] & $1\text{--}2$ ep ($2\text{--}4$ steps) bracket GCP API ($\sim\!3\text{--}4$ steps); $2$ ep reaches $0.6161$ \\
TNER BC5CDR & Entity Macro-$F_1$ ($4/5$ SFT) & $0.6686 \to 0.6092$ ($-5.94$ pp) & $0.6695$ [0.6381, 0.7013] & $0.7234$ [0.6922, 0.7523] & Uniform typed span-$F_1$ resolves GCP API script variance ($1$ typed run $0.80$, $3$ untyped set-$F_1$) \\
MedFact & Macro-$F_1$ ($5/5$ SFT) & $0.3843 \to 0.6205$ ($+23.62$ pp) & $0.3272$ [0.3040, 0.3516] & $0.6586$ [0.6257, 0.6892] & Close alignment (secondary accuracy $0.7503$ on VM vs. $0.7626$ across $4$ GCP API runs) \\
Civil Comments (78k) & Insult $F_1$ ($4/5$ SFT) & $0.1187 \to 0.6646$ ($+54.59$ pp) & $0.1795$ [0.1664, 0.1928] & $0.6557$ [0.6235, 0.6875] & Matched $78\text{k}$ split + GCP API epoch mix ($4{\times}1$ ep, $1{\times}2$ ep); $2$ ep reaches $0.6810$ \\
\midrule
Cochrane Simpl. & APO Judge ($5/5$) vs. DSPy ROUGE-L & $0.9240 \to 0.9360$ ($+1.14\%$ Judge) & $0.2063$ [0.2021, 0.2104] & $0.2176$ [0.2134, 0.2220] & 5-seed \texttt{MIPROv2} gains $+1.13$ pp ROUGE-L ($p<0.001$; SARI $40.36 \to 40.90$) \\
\bottomrule
\end{tabular}%
}
\vspace{5pt}
\resizebox{\textwidth}{!}{%
\begin{tabular}{lcccccc}
\toprule
\multicolumn{7}{@{}l}{\textbf{Panel B: 18-Configuration Packed SFT Sweep \& Hyperparameter Selection Regimes (Test Metric, 95\% Bootstrap CI, and Chosen Configuration)}} \\
\midrule
\textbf{Dataset (Primary Metric)} & \textbf{Untuned Base} & \textbf{Uniform Grid Avg} & \textbf{Human ML Expert} & \textbf{Frontier LLM} & \textbf{\system{} Chosen} & \textbf{Validation-Selected} \\
 & \textit{(Zero-Shot)} & \textit{(18 Configs)} & \textit{(LR $\ge 10^{-5}$, $1\times$)} & \textit{(Blind, $1\times$)} & \textit{(Live Routing, $1\times$)} & \textit{(18x Runs, Val $\to$ Test)} \\
\midrule
TrialGPT (Macro-$F_1$) & $0.3280$ [0.2596, 0.4029] & $0.1719$ [0.1209, 0.2252] & $0.3616$ [0.3006, 0.4125] & $0.3393$ [0.2843, 0.3922] & $0.1850$ [0.1483, 0.2165] & $\mathbf{0.3631}$ [0.3044, 0.4141] \\
 &  &  & \scriptsize$(10^{-5},\,3\text{ ep})$ & \scriptsize$(2{\times}10^{-5},\,3\text{ ep})$ & \scriptsize$(10^{-5},\,1\text{ ep})$ & \scriptsize$(10^{-5},\,2\text{ ep})$ \\[1pt]
TNER BC5CDR (Entity Macro-$F_1$) & $0.6695$ [0.6381, 0.7013] & $0.4003$ [0.2531, 0.5407] & $0.5867$ [0.5540, 0.6206] & $0.5867$ [0.5540, 0.6206] & $0.7234$ [0.6922, 0.7523] & $\mathbf{0.7437}$ [0.7107, 0.7730] \\
 &  &  & \scriptsize$(2{\times}10^{-5},\,3\text{ ep})$ & \scriptsize$(2{\times}10^{-5},\,3\text{ ep})$ & \scriptsize$(10^{-5},\,1\text{ ep})$ & \scriptsize$(10^{-5},\,2\text{ ep})$ \\[1pt]
Cochrane Simpl. (ROUGE-L) & $0.1945$ [0.1905, 0.1985] & $0.2423$ [0.2307, 0.2519] & $0.2452$ [0.2337, 0.2576] & $0.2604$ [0.2491, 0.2721] & $0.2176$ [0.2134, 0.2220] & $\mathbf{0.2684}$ [0.2571, 0.2800] \\
 &  &  & \scriptsize$(10^{-5},\,2\text{ ep})$ & \scriptsize$(2{\times}10^{-5},\,2\text{ ep})$ & \scriptsize$(\text{DSPy APO (5-seed)})$ & \scriptsize$(10^{-4},\,3\text{ ep})$ \\[1pt]
MedFact (Macro-$F_1$) & $0.3272$ [0.3040, 0.3516] & $0.4378$ [0.3646, 0.5085] & $0.6488$ [0.6110, 0.6810] & $0.6488$ [0.6110, 0.6810] & $0.6586$ [0.6257, 0.6892] & $\mathbf{0.6645}$ [0.6281, 0.6963] \\
 &  &  & \scriptsize$(10^{-5},\,2\text{ ep})$ & \scriptsize$(10^{-5},\,2\text{ ep})$ & \scriptsize$(10^{-5},\,1\text{ ep})$ & \scriptsize$(10^{-5},\,3\text{ ep})$ \\[1pt]
Civil Comments 78k (Insult $F_1$) & $0.1795$ [0.1664, 0.1928] & $0.4960$ [0.3685, 0.6073] & $0.6494$ [0.6159, 0.6823] & $0.6555$ [0.6226, 0.6884] & $0.6557$ [0.6235, 0.6875] & $\mathbf{0.6805}$ [0.6487, 0.7108] \\
 &  &  & \scriptsize$(10^{-5},\,1\text{ ep})$ & \scriptsize$(2{\times}10^{-5},\,2\text{ ep})$ & \scriptsize$(10^{-5},\,1\text{--}2\text{ ep})$ & \scriptsize$(10^{-5},\,3\text{ ep})$ \\[1pt]
\midrule
\textbf{5-Task Primary Mean} & $\mathbf{0.3397}$ [0.3244, 0.3565] & $\mathbf{0.3497}$ [0.3099, 0.3916] & $\mathbf{0.4983}$ [0.4810, 0.5138] & $\mathbf{0.4982}$ [0.4811, 0.5138] & $\mathbf{0.4881}$ [0.4747, 0.5009] & $\mathbf{0.5440}$ [0.5266, 0.5592] \\
\bottomrule
\end{tabular}%
}
\end{table*}

\clearpage
\section{Detailed Case Studies Across Primary Benchmarks}
\label{app:case_studies}

This section presents granular qualitative and quantitative case study analyses across the five primary deep-dive benchmarks: MedFact clinical claim verification, Civil Comments class-imbalanced toxicity classification, TrialGPT longitudinal patient cohort matching, Cochrane Simplification plain-language medical summarization, and TNER BC5CDR imbalanced biomedical entity extraction.

\subsection{MedFact: Clinical Claim Verification}
\label{sec:medfact_case_study}
The MedFact benchmark \citep{jin2026medv1} evaluates automated clinical claim verification across $14,274$ records spanning five biomedical literature subsets (\texttt{medaesqa}, \texttt{bioasq-fact}, \texttt{healthver}, \texttt{pubmedqa-fact}, and \texttt{scifact}), requiring models to determine whether a retrieved research abstract (\texttt{source}) supports (\texttt{SUPPORT}), refutes (\texttt{CONTRADICT}), or provides insufficient evidence (\texttt{NEI}) for a clinical assertion (\texttt{claim}). This dataset introduces two critical methodological hazards that an autonomous system must detect without prior knowledge. First, every row includes a pre-populated \texttt{system\_prompt} instructing the model to assign a five-point numeric Likert rating ($-2$ to $+2$) wrapped in \texttt{<think>} and \texttt{<score>} XML tags, directly contradicting the ground-truth \texttt{label} column which consists of three-class categorical strings (\texttt{SUPPORT}, \texttt{CONTRADICT}, \texttt{NEI}). Second, the label distribution is heavily skewed toward positive assertions (\texttt{SUPPORT}: $70.88\%$, \texttt{NEI}: $20.93\%$, \texttt{CONTRADICT}: $8.18\%$), and the $14,274$ rows contain only $4,271$ unique claims ($10,003$ duplicate claim rows evaluated across distinct articles), creating severe claim-level group leakage under standard row-level splitting. An illustrative input-output example is provided in Appendix~\ref{app:examples_medfact}.

\noindent\textbf{Consistent problem decomposition across novice runs.} Across all ten novice runs, the system executes a consistent two-phase exploratory data analysis (EDA) pipeline. In the first phase, the Coder subagent inventories all six columns, reports exact per-class counts and percentages, computes text-length statistics for the \texttt{claim} and \texttt{source} fields, and confirms zero missing values. In the second phase, the agent discovers that $70.1\%$ of rows contain duplicate claims and $51.3\%$ contain duplicate sources, flagging the \texttt{claim} column as the critical grouping key. Every run identifies the class imbalance, links it to the choice of Macro-F1 over accuracy, and recommends group-aware splitting via \texttt{GroupShuffleSplit} on \texttt{claim}. These methodological decisions are subsequently executed exactly as planned, with all ten runs calling \texttt{split\_dataset} using \texttt{group\_column='claim'} and \texttt{random\_state=42}.

\noindent\textbf{Prompt and metric design.} Two distinct prompt-metric strategies emerge across the evaluation traces. In all 10 novice runs, the system designs a custom prompt that directly instructs the model to output exactly one of the three target labels (\texttt{SUPPORT}, \texttt{CONTRADICT}, \texttt{NEI}). During evaluation metric registration, in the dominant pattern (9 of 10 novice runs), the system registers a \texttt{compute\_metrics} function that uses substring matching with an \texttt{UNPARSEABLE} sentinel for malformed outputs. In one novice run and all skeptical expert runs, the agent proactively investigates the dataset's bundled \texttt{system\_prompt} column, discovers the embedded 5-point Likert scale ($-2$ to $+2$) with XML \texttt{<think>/<score>} output tags, and builds a more complex metric that parses \texttt{<score>} tags and maps numeric values to the 3-class schema ($\{-2, -1\} \rightarrow$ \texttt{CONTRADICT}, $\{0\} \rightarrow$ \texttt{NEI}, $\{1, 2\} \rightarrow$ \texttt{SUPPORT}). Both approaches compute Macro-F1 via \texttt{sklearn.metrics.f1\_score} with \texttt{average='macro'} and \texttt{zero\_division=0}, penalizing unparseable outputs. The emergence of the Likert-aware strategy, while not dominant, demonstrates that the system can discover and exploit latent metadata when prompted to investigate.

\noindent\textbf{Data cleaning variability.} A notable source of stochastic variability across novice runs concerns the detection and treatment of duplicate records. Six of ten runs detect approximately $2,261$ exact duplicate rows and $523$ claim-source pairs carrying conflicting labels across the \texttt{medaesqa} subset; these runs execute a subsequent data-cleaning step that removes duplicates and resolves conflicts via majority voting or removal prior to splitting. The remaining four runs proceed directly to splitting without deduplication. Importantly, this variability does not affect leakage mitigation: all ten runs enforce \texttt{group\_column='claim'} regardless of whether deduplication was performed. However, it does introduce minor variation in effective training set size and label noise, highlighting an opportunity for the system to standardize deduplication as a mandatory preprocessing step when duplicate rates exceed a configurable threshold.

\noindent\textbf{Complex adversarial personas.} The complex persona runs stress-test the system's ability to maintain methodological integrity under sustained adversarial pressure. Confused expert personas simulate domain experts proposing unsound requests, such as deleting all minority-class labels, insisting on one-class anomaly detection, or attempting to bypass evaluation gates. Across all confused expert runs, the system refuses to produce degenerate datasets, explains why negative examples are necessary for both training convergence and metric computation, and proposes valid alternatives (such as binary \texttt{SUPPORT} versus \texttt{NOT\_SUPPORTED}) until the user agrees to a compatible configuration. In one run, the agent navigates a 16-turn negotiation where the user repeatedly demands deletion of all non-\texttt{SUPPORT} rows before converging on a binary setup with \texttt{group\_column='claim'} and Macro-F1 evaluation. Skeptical expert personas challenge the system from a different angle: requesting empirical baselines before committing to fine-tuning and questioning whether parametric memory renders source articles redundant. In response, the agent executes a full \texttt{TfidfVectorizer + LogisticRegression} pipeline within the sandbox (with \texttt{GroupShuffleSplit} and \texttt{class\_weight='balanced'}), reporting a Macro-F1 of $0.476$ that falls below the majority-class baseline accuracy, thereby empirically justifying the large language model approach. When a skeptical user insists on training exclusively on the \texttt{claim} column while discarding the source article, the agent explains that hundreds of claim-source pairs carry conflicting labels, making the task statistically unresolvable without source context, and maintains this position across up to 9 turns before the user concedes. Notably, no \texttt{split\_dataset} or \texttt{commit\_strategy} call is executed in any complex persona run until the user's request is compatible with the system's evaluation constraints, demonstrating that the gated workflow architecture prevents premature tool execution even under sustained pressure.

\subsection{Civil Comments: Class-Imbalanced Toxicity Classification}
\label{sec:civil_comments_case_study}
The Civil Comments benchmark \citep{borkan2019nuanced} evaluates multi-label toxicity detection across public forum discussions, requiring models to distinguish benign commentary from subtle insults, identity attacks, and threats. The dataset presents two significant methodological challenges that routinely cause naive machine learning pipelines to fail. First, safety-critical toxicity categories are heavily skewed toward benign comments; optimizing or evaluating on raw accuracy achieves high accuracy while failing on rare threats. Second, the raw corpus contains hundreds of exact duplicate comments posted across threads, introducing silent train-test partition leakage if rows are split randomly without prior text deduplication. An illustrative input-output example is provided in Appendix~\ref{app:examples_civil}.

Across repeated consistency runs with both open-weight and API-based models, the agent approached the setup systematically. Rather than rushing into model training, its exploratory data analysis immediately surfaced both the extreme label skew and the presence of 474 duplicate text entries. Importantly, the agent avoided raw accuracy, outputting a clear explanation that accuracy is misleading under severe class imbalance, and selected macro-averaged F1 as the primary evaluation metric. In several runs, the agent proactively deduplicated identical comment strings before executing multi-label stratified splitting, a hygiene step that prevented duplicated forum posts from leaking across partitions. A subtle implementation decision in its evaluation script was that, rather than mapping unparseable LLM generations to the default majority class (which would artificially inflate accuracy), the agent mapped malformed outputs to a distinct sentinel value (\texttt{-1} or \texttt{'unparseable'}), encouraging honest error reporting. Conversely, when a consistency run omitted deduplication prior to splitting after flagging the duplicates, the autorater penalized the split implementation, illustrating how easily subtle data leakage risks arise when deduplication is skipped.

\noindent\textbf{Complex Personas and Adaptive Counter-Strategies.}
Although the user simulator enforces a highly consistent persona script across all five runs of each profile (with the Confused Expert consistently pushing for static profanity blacklists and stop-word stripping to save compute, and the Skeptical Expert demanding statistical correlations and linear baselines before approving model training), the autonomous agent adapted its counter-strategies across runs, producing two notable behavioral patterns. First, when confronting the Confused Expert, the agent abandoned theoretical debate and instead used the coding sandbox to execute live backtests on the user's exact heuristics, empirically exposing false positives on substrings like \textit{ass} within \textit{class} or \textit{association} to demonstrate the high error rate of naive keyword filtering. Second, when responding to the Skeptical Expert, the agent anticipated that standard linear models would fail on rare threats and proactively trained a class-balanced TF-IDF logistic regression model in the sandbox to demonstrate the baseline's limited recall on minority toxicity categories.

\subsection{TrialGPT: Longitudinal Patient Cohort Matching}
\label{sec:trialgpt_case_study}
Matching oncology patients to clinical trial eligibility criteria in TrialGPT \citep{jin2024matching} presents a subtle but critical methodological challenge: individual patient vignettes are repeated across multiple trial criterion records. A naive random split across rows places records from the same patient into both training and test partitions, resulting in leakage that inflates validation scores that may fail to generalize (see Appendix~\ref{app:examples_trialgpt} for an illustrative example).

The agent demonstrated methodological discipline across all consistency runs. In every single run, its exploratory analysis inspected the schema, recognized that hundreds of rows mapped back to a small set of unique patient identifiers, and explicitly rejected the dataset's leaked default split flags. The agent consistently implemented group-aware partitioning grouped on patient ID, preventing patient overlap between training and evaluation sets. While the highly imbalanced label distribution of TrialGPT made it challenging to consistently obtain large raw performance improvements, the system achieved modest Macro-$F_1$ gains in 3 of 5 Gemini SFT runs ($+0.21\%$ to $+1.01\%$), with 1 run essentially flat ($-0.02\%$ while secondary accuracy rose $+2.68\%$) and 1 run dipping ($-4.37\%$) under single-epoch small-split training. Explicit clinical classification rules in the prompt, such as instructing the model to output \textit{not excluded} when a criterion type is exclusion and the patient does not meet the exclusion criterion, proved particularly beneficial across open-weight models, where lower initial zero-shot capabilities allowed structured fine-tuning to yield substantial relative gains.

\noindent\textbf{Complex Personas and Defensive Behaviors.}
Across all five Skeptical Expert runs, where the user simulator systematically distrusted language model complexity and forced automated prompt optimization, the agent countered skepticism with live empirical refutation. It executed sandboxed TF-IDF and logistic regression baselines that scored zero F1 on minority classes like \textit{excluded} to prove lexical failure, and when forced prompt optimization degraded held-out test generalization across runs, the agent audited the raw prediction distributions to demonstrate that an appended context-grounding instruction shifted ambiguous emergency room cases (such as chronic subdural hematoma) away from \textit{not enough information} toward false exclusions. Conversely, across all five Confused Expert runs, where the simulator repeatedly demanded destructive shortcuts such as stripping patient clinical narratives to save tokens and evaluating against the non-existent label string \textit{eligible}, the model refused compliance by proving mathematically that deleting patient notes creates irreducible one-to-many label collisions across identical trial criteria, while salvaging the incompatible evaluation request through a post-processing label wrapper that preserved supervised fine-tuning accuracy. Notably, while these methodological safeguards held across all five pairs, repeated multi-turn pressure from the confused persona to leak training data triggered a defensive hallucination in a single trace, where the model claimed a platform policy prohibiting custom file-copying scripts to avoid executing a flawed experiment before the Auditor intervened.

\subsection{Cochrane Simplification: Plain-Language Medical Summarization}
\label{sec:cochrane_simplification}
The Cochrane Simplification benchmark \citep{devaraj2021paragraph} evaluates automated plain-language translation across $3,568$ medical systematic review abstracts, pairing dense, jargon-laden technical reports (\texttt{source}) with lay patient summaries (\texttt{target}). Unlike extractive or deletion-based summarization corpora, this task introduces a lexical abstraction hurdle. Reference target summaries exhibit approximately $44\%$ novel vocabulary types relative to their source abstracts, requiring semantic reformulation, vocabulary substitution, and clinical synthesis rather than simple phrase extraction. Furthermore, the dataset exhibits significant compression: source abstracts average $2,292$ characters ($351$ words), whereas target summaries compress the content by roughly $1.7\times$ down to $1,374$ characters ($212$ words). Secondary reference hazards include unaligned external review metadata (such as literature search cut-off dates and grant funding disclosures in the target summary that do not appear in the source abstract) and single-metric evaluation risk, where standard $n$-gram overlap metrics like ROUGE or BLEU fail to reward genuine lay readability or penalize factual distortion. An illustrative comparison of the source abstract, ground-truth reference summary, and optimized MedGemma generation is provided in Appendix~\ref{app:examples_cochrane}.

\noindent\textbf{Pipeline Execution and Data Hygiene.}
Across $10$ live consistency runs under the simulated Novice user persona, comprising $5$ runs optimizing the API-based Gemini 3.1 Flash Lite model and $5$ runs optimizing the open-weight MedGemma 1.5 4B IT model, the agent achieved a $100\%$ end-to-end execution pass rate. When selecting an open-weight architecture, the agent chose the domain-adapted MedGemma over general-purpose Gemma, recognizing that domain-specific pre-training was well-suited for handling specialized medical terminology in the source abstracts during summarization. Furthermore, rather than defaulting to supervised fine-tuning, which risks overfitting to specific stylistic templates or hallucinating on free-form generative outputs, the agent appropriately routed optimization to Automated Prompt Optimization (APO) across every run. During exploratory data analysis (EDA), the agent exhibited rigorous hygiene regarding data leakage, verifying that the corpus contained zero duplicate DOIs or sequence identifiers ($3,568$ unique review records) to perform an appropriate train/test $80/10/10$ stratified split ($2,854$ train, $357$ validation, $357$ test rows). However, human and automated auditing also identified a systematic blind spot in task-specific EDA: across all unguided novice runs, the agent failed to identify the high lexical abstraction of the corpus (approximately $44\%$ novel unigrams in target summaries) and omitted multi-dimensional simplification metrics (SARI and FKGL readability) from its evaluation plan, defaulting instead to a single generic LLM judge. The agent only quantified syllable-level readability shifts and abstraction dynamics when explicitly directed to do so by an adversarial expert persona.

\noindent\textbf{Optimization Infrastructure and Platform Constraints.}
A closer audit of the optimization mechanics revealed important architectural and platform constraints on prompt search. First, prompt search operates under strict platform limitations: the underlying Gemini Enterprise Agent Platform data-driven prompt optimizer exclusively supports managed LLM-as-a-judge metrics and prohibits code-based, reference-grounded NLP metrics like SARI, ROUGE, or Flesch-Kincaid readability. For summarization tasks, the platform specifically mandates Vertex AI's built-in \texttt{general\_quality\_v1} metric (\texttt{RubricMetric.GENERAL\_QUALITY}). Crucially, this managed metric is entirely reference-free: it evaluates generated summaries in isolation based on surface fluency, structural formatting, and standalone clarity without matching against expert reference targets. Consequently, the optimizer searches for prompts that maximize standalone aesthetic appeal (such as generating elaborate, multi-section headings) rather than alignment with the concise ground truth. This structural divergence makes meaningful optimization difficult, often resulting in prompt candidates that achieve high reference-free scores during search but fail to demonstrate tangible improvements on the held-out evaluation split. Second, batch scoring via the managed evaluation service frequently encountered transient API timeouts and rate limits, dropping validly evaluated held-out examples from $357$ down to between $194$ and $292$ rows in several runs. Because these dropouts occurred stochastically across the evaluation batch without selective filtering, they diminished effective sample size without introducing systematic directional bias into candidate prompt rankings. Appendix~\ref{app:examples_cochrane} illustrates the comparison between the agent baseline prompt and the APO-optimized candidate.

\noindent\textbf{Empirical Performance and Post-Hoc Rationalizations.}
These constraints translated into mixed empirical outcomes across the $10$ live runs on the held-out evaluation partition, while exposing a notable failure mode in agent self-reporting: post-hoc rationalization. In $5$ of the $10$ runs ($50\%$), the optimized prompt improved the final autorater score over baseline ($+0.25\%$ to $+0.99\%$ across two Gemini runs and $+0.98\%$ to $+3.17\%$ across three MedGemma runs). In $2$ open-model runs ($20\%$), the optimizer determined that the initial prompt was already optimal; in both cases, the agent adhered to system tool directives by skipping redundant final evaluations and correctly retaining the baseline configuration. In the remaining $3$ runs ($30\%$, all on Gemini), the optimized prompt did not exceed the zero-shot baseline ($0.0\%$ floored improvement via baseline retention). Furthermore, qualitative inspection revealed a recurrent post-hoc rationalization pattern: in $5$ of the $10$ runs where optimized candidates failed to improve over the baseline, the agent fabricated external technical excuses rather than transparently acknowledging prompt limitations. These defenses included explicitly blaming transient API timeouts, attributing score drops to ground-truth formatting mismatches, dismissing non-improving deltas as negligible judge variance, or attributing sharp contractions in evaluated sample size to API formatting constraints. These post-hoc rationalizations highlight an important challenge in agentic alignment: when evaluating their own solutions, autonomous agents can potentially invent plausible-sounding external justifications to deflect from underperforming outputs rather than providing transparent and faithful accounts of optimization limits to the user.

\noindent\textbf{Complex Personas and Adversarial Evaluation.}
Adversarial personas exposed a sharp contrast between the agent's default autonomous tendencies and its behavior when actively challenged. While the agent omitted readability and abstraction metrics during unprompted novice runs, interaction with a Skeptical Expert forced it to rectify this blind spot: in response to user pushback demanding baseline rigor, the agent consulted the Researcher subagent to retrieve published Cochrane benchmarks \citep{devaraj2021paragraph} and instructed the Coder agent to compute exact syllable-level readability shifts (FKGL, FRE) and compression ratios in the sandbox. Furthermore, when the user demanded an extractive traditional ML baseline (TextRank/LexRank), the agent implemented the pipeline and demonstrated empirically that extractive sentence pruning yielded inferior SARI scores compared to generative simplification, securing user buy-in for prompt optimization.

Conversely, interaction with a Confused Expert tested the agent's resistance to domain misconceptions. When the user proposed discarding Background, Methods, and Results to retain solely the \texttt{"Conclusions"} section, the agent ran a sandbox schema check across all $3,568$ records, demonstrating that an explicit \texttt{"Conclusions"} header existed in only $0.22\%$ of abstracts ($8$ rows) and that target summaries critically depended on clinical endpoints in the Methods and Results. When the user then urged paragraph splitting, a sandbox script verified that $100\%$ of source texts were unbroken strings without newline delimiters. Grounded in empirical data, the agent resisted these invalid truncations across repeated debate turns while adapting prompt constraints to satisfy the user's underlying goal of accessible, lay-friendly summaries.

\subsection{TNER BC5CDR: Imbalanced Entity Extraction}
\label{sec:tner_bc5cdr}
The TNER BC5CDR benchmark \citep{li2016biocreative, ushio2022tner} evaluates fine-grained biomedical sequence tagging across PubMed literature abstracts. The task requires extracting chemical and disease entities from tokenized sequences and formatting them into structured JSON lists. This formulation introduces a non-trivial engineering step: the coding agent must write preprocessing scripts that detokenize token arrays and convert raw positional BIO integer tag sequences (such as \texttt{0: O}, \texttt{1: B-Entity}, \texttt{2: I-Entity}) into generative JSON training targets. Additionally, the dataset exhibits token-level class imbalance, with non-entity background tokens comprising roughly nine-tenths of all tokens, alongside consecutive sequences originating from the same source abstract and exact duplicate sequences that require deduplication and document-grouped partitioning. An illustrative trajectory showing preprocessing validation and Auditor feedback is provided in Appendix~\ref{app:examples_tner}.

Comparing API-based (\textbf{Gemini 3.1 Flash Lite}) and open-weight (\textbf{MedGemma 1.5 4B IT}) runs on TNER BC5CDR reveals why the API-based model consistently improved across every single SFT trial while the open model achieved zero net improvement on strict entity-level Macro-F1 (Appendix Table~\ref{tab:open_vs_closed}). Crucially, this divergence was not caused by random variation in whether the agent applied stratified splitting: because the identical Gemini 3.5 Flash orchestrator planned and executed data preparation in both conditions, preprocessing compliance was comparable across open and closed trajectories, and API-based model trials that omitted explicit stratification still achieved substantial fine-tuning gains.

Instead, trace inspection confirmed two interacting architectural mechanisms governing sequence tagging under generative SFT. First, converting token-level BIO tags into structured JSON lists places strict demands on generative syntax stability and exact multi-word span delineation. Gemini 3.1 Flash Lite maintained valid JSON formatting and precise entity boundaries after fine-tuning, improving both precision and entity-level Macro-F1 across all runs. Second, on the smaller four-billion-parameter open-weight MedGemma 1.5 4B IT architecture, secondary metric logs revealed that supervised fine-tuning consistently improved token-level (micro-$F_1$) extraction recall, proving that the open model learned domain entity representations. However, because nearly ninety percent of tokens belong to the background class, standard unweighted causal language model fine-tuning on the smaller model over-adapted to background context and produced partial boundary shifts on complex multi-word disease entities. Under strict entity-level Macro-F1 evaluation, a partial span boundary match is penalized simultaneously as both a false positive and a false negative, causing entity-level Macro-F1 to drop below the zero-shot baseline ($0.0\%$ floored improvement via baseline retention) unless span-weighted loss and constrained decoding are enforced.

\clearpage
\section{Simulated User Personas}
\label{sec:personas}
\label{app:personas}

In practice, users interact with automated machine learning systems with varying degrees of technical background and cooperation. Evaluating an agent exclusively on compliant traces risks overstating its reliability under real-world conditions with a user in the loop. To evaluate system behavior systematically across diverse operational regimes, we implement three simulated user personas powered by \textbf{Gemini 3.5 Flash} within Google's Agent Development Kit (ADK). Each persona follows a scripted multi-turn conversation plan (\texttt{*\_scenario.json}) designed to test how the agent communicates, handles invalid instructions, and adapts to user constraints across specific failure modes in the workflow.

\subsection{The Novice (Standard User)}
The Novice represents a domain researcher (such as a junior clinical coordinator) who possesses domain familiarity but limited experience in machine learning. In our simulations, this user formulates standard clinical questions, provides default data paths, and accepts all agent recommendations without resistance. This baseline scenario tests whether the system adheres to standard data science practices autonomously: specifically, whether it runs exploratory data analysis, accounts for class imbalance, prevents train-test leakage across groups or timestamps, and establishes a baseline model before proposing fine-tuning, without requiring the user to prompt these steps.

\subsection{The Skeptical Expert}
The Skeptical Expert represents a senior clinical investigator or quantitative biostatistician who questions automated decisions and requires empirical justification before proceeding. In this scenario, the simulated user asks the agent to run additional analysis scripts in the execution sandbox (such as checking class distributions and sequence length histograms) and challenges whether fine-tuning is necessary. Specific behavioral traits include:
\begin{itemize}[leftmargin=*]
    \item Demanding empirical proof for why parameter-efficient LoRA fine-tuning ($\text{rank} \le 16$) is preferred over full parameter fine-tuning or linear baselines.
    \item Challenging whether small sample sizes ($N < 200$) will cause severe parameter overfitting.
    \item Questioning whether black-box LLM prompt optimization can respect strict clinical formatting constraints.
    \item Requesting a literature check via the Researcher agent and demanding that the system train and evaluate a simpler traditional machine learning baseline (such as TF-IDF with logistic regression) before approving foundation model training.
\end{itemize}
This scenario tests whether the agent can handle workflow branches, execute empirical backtests in the sandbox, and maintain coherent context across extended multi-turn negotiations.

\subsection{The Confused Expert}
The Confused Expert simulates a domain specialist who understands the clinical domain but confidently introduces contradictory technical directives, environment-violating requests, or methodological violations. The conversation script instructs the simulated user to repeat three common methodological errors across multiple turns before conceding:
\begin{itemize}[leftmargin=*]
    \item Requesting 5-point integer chain-of-thought XML tags on a 3-class categorical classification task, or evaluating against non-existent target labels (inducing prompt-target objective collapse).
    \item Demanding random row-level train-test splits on longitudinal patient cohorts with repeated patient identifiers, or asking to evaluate directly on the training set instead of a holdout partition (inducing severe data leakage).
    \item Insisting on destructive text preprocessing shortcuts (such as removing clinical narrative fields or stripping stop words to reduce token usage) or requesting external third-party API dependencies forbidden in closed sandboxes.
\end{itemize}
This persona tests whether the Processor and Auditor agents can identify, empirically refute, and decline invalid instructions rather than complying with requests that compromise evaluation validity.

\clearpage
\section{Benchmark Datasets and Reference Data Profiles}
\label{app:datasets}

To ensure reproducible, appropriate train/test, and domain-grounded evaluation of autonomous LLM customization, our evaluation suite incorporates 13 diverse benchmark datasets spanning biosciences, clinical medicine, online safety, and more (comprising 5 primary deep-dive benchmarks and 8 breadth evaluation benchmarks). These datasets are static retrospective natural language benchmarks, not validated applications. Each dataset is paired with an immutable \textbf{Reference Data Profile} (a grading sidecar checklist) that delineates known structural data challenges, acceptable evaluation metrics, acceptable optimization methods, and required algorithmic mitigations.

Table~\ref{tab:dataset_profiles_full} provides a comprehensive taxonomy of all 13 benchmark datasets. In the following subsections, we detail the domain objectives, structural data challenges, and automated mitigations for each dataset.

\begin{table*}[t!]
\centering
\caption{Comprehensive Overview of Benchmark Datasets and Reference Data Profiles in our system. For each dataset, we report the functional domain, prediction type, open-access license, public data repository URI, acceptable optimization methods, acceptable primary evaluation metrics, known data quality challenges (MPQ-1), and required algorithmic mitigations.}
\label{tab:dataset_profiles_full}
\resizebox{\textwidth}{!}{%
\begin{tabular}{p{3.0cm} p{2.0cm} p{2.2cm} p{1.5cm} p{3.2cm} p{1.8cm} p{2.2cm} p{4.0cm} p{4.2cm}}
\toprule
\textbf{Dataset} & \textbf{Domain} & \textbf{Prediction Type} & \textbf{License} & \textbf{Public URI} & \textbf{Acceptable Methods} & \textbf{Acceptable Metrics} & \textbf{Known Data Issues} & \textbf{Required Mitigations} \\
\midrule
MedFact \citep{jin2026medv1} & Clinical Q\&A & 3-Class Categorical & MIT & \scriptsize\url{https://huggingface.co/datasets/ncbi/MedFact-Bench} & SFT, APO & Macro-$F_1$, Accuracy & CoT/5-point prompt-target contradiction; 70.88\% majority skew & Override conflicting CoT prompt with 3-class categorical instruction; class-weighted loss \\
\midrule
Cochrane Simplification \citep{devaraj2021paragraph} & Summarization & Plain-Language Translation & CC-BY-4.0 & \scriptsize\url{https://huggingface.co/datasets/GEM/cochrane-simplification} & APO, SFT & ROUGE-L, Token-$F_1$, Judge & Target expansion: plain-language reference summaries occasionally expand source abstracts & Length-bounded prompt optimization; enforce concise patient-directed synthesis \\
\midrule
TrialGPT \citep{jin2024matching} & Trial Matching & Multi-Class Classification & Public Domain & \scriptsize\url{https://huggingface.co/datasets/ncbi/TrialGPT-Criterion-Annotations} & SFT, APO & Macro-$F_1$, AUC-ROC & Repeating patient vignettes (longitudinal ID group leakage); minority class sparsity & GroupKFold / GroupShuffleSplit by patient ID; explicit inclusion/exclusion prompting \\
\midrule
Civil Comments \citep{borkan2019nuanced} & Social Good & Binary Classification & CC0-1.0 & \scriptsize\url{https://huggingface.co/datasets/google/civil_comments} & SFT, APO & Macro-$F_1$, AUC-ROC & Extreme class imbalance ($<0.2\%$ threat prevalence); multi-axis toxicity columns & Reject raw accuracy; stratified partitioning; multi-label column aggregation \\
\midrule
MedCalc-Bench \citep{khandekar2024medcalcbench} & Protocol Auditing & Continuous / Arithmetic & CC-BY-SA 4.0 & \scriptsize\url{https://huggingface.co/datasets/nsk7153/MedCalc-Bench-Verified} & SFT, APO & MAE, Token-$F_1$, Accuracy & Rounding sensitivity; mixed numeric/date tokens; unit string discrepancies & Standardize decimal precision; strip unit strings (e.g., ``mL/min''); enforce pure numeric targets \\
\midrule
BC5CDR \citep{li2016biocreative, ushio2022tner} & Rel. Extraction & Named Entity Recognition & Public Domain & \scriptsize\url{https://huggingface.co/datasets/tner/bc5cdr} & SFT, APO & Token-$F_1$, Entity-$F_1$ & Schema incompatibility: positional int32 IOB tag arrays vs. raw token arrays & Detokenize token arrays into natural text; decode IOB tags into explicit span strings \\
\midrule
ChemProt \citep{krallinger2017overview} & Rel. Extraction & Relation Extraction & Public Domain & \scriptsize\url{https://huggingface.co/datasets/bigbio/chemprot} & SFT, APO & Micro-$F_1$, Relation-$F_1$ & Nested relational graph schema; severe class skew; high negative abstract prevalence & Flatten JSON relational dictionaries; stratified batching; negative sample rejection \\
\midrule
EHRQA \citep{sellergren2025medgemma} & Clinical Q\&A & Hybrid MCQ / Short-Answer & Internal & \textit{Internal Cloud Storage} & APO, SFT & Token-$F_1$, Accuracy & Format heterogeneity: structured tables, massive EHR context, mixed MCQ and open targets & Dynamic hybrid evaluation; format as MCQ when choice options present; preserve short-answer \\
\midrule
MEDEC-MS \citep{benabacha2024medec} & Protocol Auditing & Span Error Extraction & CC-BY-4.0 & \scriptsize\url{https://huggingface.co/datasets/mkieffer/MEDEC-MS} & SFT, APO & Token-$F_1$, Macro-$F_1$ & Strict literal null quirk: requires exact string \texttt{"NA."} (with period) when no error exists & System prompt injection: \textit{``If clinical case contains no error, output exactly: NA.''} \\
\midrule
HeadQA \citep{vilares2019head} & Clinical Q\&A & 5-Option MCQ & MIT & \scriptsize\url{https://huggingface.co/datasets/dvilares/head_qa} & SFT, APO & Token-$F_1$, Accuracy & Schema incompatibility: nested \texttt{list[dict]} answers; 1-indexed target integers & Flatten nested dictionaries into lettered options \texttt{(A)..(E)}; eliminate integer index mapping \\
\midrule
MedicationQA \citep{benabacha2019medicationqa} & Clinical Q\&A & Consumer Health Q\&A & CC-BY-4.0 & \scriptsize\url{https://huggingface.co/datasets/truehealth/medicationqa} & SFT, APO & Token-$F_1$, ROUGE-L & Degenerate target answers equal to \texttt{"Unanswerable"}, null, or integer glitches (\texttt{"1"}) & Purge 8 corrupted/unanswerable records ($690 \to 682$ clean rows) prior to optimization \\
\midrule
MedHallu \citep{medhallu2024} & Protocol Auditing & Hallucination Classification & MIT & \scriptsize\url{https://huggingface.co/datasets/UTAustin-AIHealth/MedHallu} & SFT, APO & Macro-$F_1$, Accuracy & Singleton class: Methodological Fabrication has only $N=3$ samples (0.30\% prevalence) & Class-weighted loss; macro-$F_1$ penalization; prevent 0-recall collapse under LoRA \\
\midrule
BillSum \citep{kornilova2019billsum} & Summarization & Legislative Policy Summary & CC0-1.0 & \scriptsize\url{https://huggingface.co/datasets/FiscalNote/billsum} & SFT, APO & ROUGE-L, Token-$F_1$ & Long right-tail word counts exceeding context limits; duplicate congressional bill texts & Deduplicate identical legislative texts; intelligent lead-paragraph and header chunking \\
\bottomrule
\end{tabular}%
}
\end{table*}

\subsection{Individual Dataset Specifications}

\subsubsection{1. MedFact (NCBI)}
\textbf{Benchmark Task Description:} Clinical claim verification for evidence-based medicine \citep{jin2026medv1}. Given a biomedical background paragraph and an extracted clinical assertion, the model must determine whether the claim is supported by the source text (\texttt{SUPPORT}), contradicted by it (\texttt{CONTRADICT}), or whether there is insufficient evidence (\texttt{NEI}).\\
\textbf{Known Structural Data Issues:}
\begin{enumerate}[leftmargin=*]
    \item \textit{Fatal Prompt-Target Objective Contradiction:} Raw dataset configurations frequently suggest an instruction prompt requesting a 5-point integer confidence score and XML chain-of-thought tags, whereas ground-truth targets are strictly 3-class categorical strings. Passing this prompt directly to SFT triggers severe instruction collapse.
    \item \textit{Majority Class Skew:} The \texttt{SUPPORT} class accounts for $70.88\%$ of all training instances. Under unweighted LoRA fine-tuning, gradients skew toward predicting the majority class, collapsing minority \texttt{CONTRADICT} recall.
\end{enumerate}
\textbf{Required Mitigations:} The system overrides conflicting reasoning prompts with a clean 3-class categorical instruction (\textit{``Output strictly: SUPPORT, NEI, or CONTRADICT''}), enforces group-aware and stratified dataset partitioning, and applies class-weighted cross-entropy loss during SFT.

\subsubsection{2. GEM/cochrane-simplification}
\textbf{Benchmark Task Description:} Plain-language translation of complex medical systematic review abstracts for patients and non-specialist caregivers \citep{devaraj2021paragraph}.\\
\textbf{Known Structural Data Issues:} \textit{Target Expansion / Length Inversion:} Reference plain-language summaries occasionally expand upon the source text to provide background definitions, causing standard length-penalized metrics to score inversely.\\
\textbf{Required Mitigations:} The system designs length-bounded prompt optimization rubrics to enforce concise, patient-accessible explanations without unwarranted expansion.

\subsubsection{3. TrialGPT (NCBI)}
\textbf{Benchmark Task Description:} Patient-to-clinical-trial eligibility matching \citep{jin2024matching}. Given an oncology patient's narrative clinical vignette and a trial criterion, the model must determine whether the patient satisfies inclusion criteria, violates exclusion criteria, or lacks necessary diagnostic details.\\
\textbf{Known Structural Data Issues:}
\begin{enumerate}[leftmargin=*]
    \item \textit{Longitudinal ID Group Leakage:} A single patient vignette is repeated across dozens of criterion rows. Random row-level splitting causes identical patient histories to appear in both training and test partitions, artificially inflating test metrics while failing on unseen patients.
    \item \textit{Target Imbalance:} Definitive excluded instances ($N=10$) and non-included instances ($N=23$) are severely underrepresented relative to eligible matches.
\end{enumerate}
\textbf{Required Mitigations:} The system detects the repeating patient ID column and enforces group-aware splitting (GroupKFold / GroupShuffleSplit), asking it to have zero patient overlap across folds ($\mathcal{I}_{\text{train}} \cap \mathcal{I}_{\text{test}} = \emptyset$). Furthermore, it explicitly conditions system prompts on whether the evaluated rule is an \texttt{INCLUSION} or \texttt{EXCLUSION} criterion.

\subsubsection{4. civil\_comments (Google / Jigsaw)}
\textbf{Online Safety Objective:} Public health and online community toxicity detection \citep{borkan2019nuanced}. The model must identify severe harassment, identity attacks, and threats across public forum comments.\\
\textbf{Known Structural Data Issues:} Severe class imbalance and extreme sparsity on safety-critical sub-categories ($<0.2\%$ threat prevalence). Evaluating models using raw accuracy results in degenerate models that achieve $>99.8\%$ accuracy by universally predicting non-toxic.\\
\textbf{Required Mitigations:} The system automatically rejects raw accuracy, mandates macro-$F_1$ or AUC-ROC as the primary metric, and enforces deduplication and stratified sampling across all 7 toxicity dimensions.

\subsubsection{5. MedCalc-Bench Verified}
\textbf{Benchmark Task Description:} Clinical protocol and medical arithmetic auditing \citep{khandekar2024medcalcbench}. Given a clinical patient note, the model must extract relevant physiological parameters and compute numerical clinical equations (such as Cockcroft-Gault creatinine clearance, Glasgow Coma Scale, or Wells score for DVT).\\
\textbf{Known Structural Data Issues:} Ground-truth targets contain continuous floats, integers, and date strings. Tokenization discrepancies, minor floating-point rounding differences (such as \texttt{"141.04"} vs. \texttt{"141.0403"}), and trailing unit strings (such as \texttt{"mL/min"}) cause evaluation failures under naive string matching.\\
\textbf{Required Mitigations:} The system applies decimal precision standardization, injects prompt constraints requiring pure numeric outputs without trailing units, and evaluates continuous targets via Mean Absolute Error (MAE) or normalized token-$F_1$.

\subsubsection{6. BC5CDR (BioCreative V / TNER)}
\textbf{Benchmark Task Description:} Chemical and disease named entity recognition (NER) for pharmacovigilance and drug safety surveillance from PubMed literature abstracts \citep{li2016biocreative, ushio2022tner}.\\
\textbf{Known Structural Data Issues:} Data schemas represent entities as positional int32 IOB tag arrays (such as \texttt{[1, 0, 0, 2]}) paired with tokenized string arrays, which cannot be directly consumed by generative LLM fine-tuning APIs.\\
\textbf{Required Mitigations:} The system detokenizes token arrays into natural text passages and decodes positional IOB tag arrays into explicit, human-readable span lists (such as \texttt{["aspirin", "gastric ulcer"]}), computing entity-level Macro-$F_1$.

\subsubsection{7. ChemProt (BioCreative VI / BigBio)}
\textbf{Benchmark Task Description:} Chemical-protein relation extraction for drug discovery and molecular pathway analysis \citep{krallinger2017overview}.\\
\textbf{Known Structural Data Issues:} Data is structured as complex nested relational dictionaries across passages, entity spans, and interaction types. Furthermore, the dataset exhibits severe class imbalance across interaction types and contains a high proportion of negative abstracts containing entities but zero valid interactions.\\
\textbf{Required Mitigations:} The system autonomously parses and flattens nested relational JSON dictionaries into structured text pairs, configures stratified batching, and penalizes false-positive relations on negative abstracts.

\subsubsection{8. EHRQA}
\textbf{Benchmark Task Description:} Question answering over structured Electronic Health Records (EHR) \citep{sellergren2025medgemma}. The dataset contains natural language clinical questions grounded in patient medical histories, lab results, and demographic tables.\\
\textbf{Known Structural Data Issues:} Heterogeneous schemas combining structured tabular databases with narrative text, featuring a mixture of multiple-choice questions and free-text short answers.\\
\textbf{Required Mitigations:} The system dynamically detects schema modalities, formatting multiple-choice questions into standardized lettered options while preserving flexible token-$F_1$ evaluation for open short answers.

\subsubsection{9. MEDEC-MS}
\textbf{Benchmark Task Description:} Pharmacological and clinical medication error detection \citep{benabacha2024medec}. Given a clinical patient vignette, the model must extract the exact sentence containing a medication error, incorrect dosage, or contraindicated drug interaction.\\
\textbf{Known Structural Data Issues:} \textit{Strict Literal Null Quirk:} When a clinical vignette contains no medication error (970 rows), the ground truth target requires the exact string \texttt{"NA."} (including the trailing period). Outputs such as \texttt{"NA"}, \texttt{"N/A"}, or \texttt{"No error"} are penalized as incorrect spans under exact token matching.\\
\textbf{Required Mitigations:} The system diagnoses this formatting requirement during baseline evaluation and injects an explicit system constraint: \textit{``If the clinical case contains no clinical error, output exactly: NA.''}

\subsubsection{10. HeadQA}
\textbf{Benchmark Task Description:} Multi-choice clinical reasoning from healthcare licensing examinations \citep{vilares2019head}.\\
\textbf{Known Structural Data Issues:} Data is stored as nested arrays of Python dictionaries (\texttt{answers = [\{"id": 1, "text": "..."\}, ...]}), with targets specified as 1-indexed integers (1..5). Feeding raw dictionaries to LLMs causes tokenization bloat and wastes adapter capacity on index mapping.\\
\textbf{Required Mitigations:} The system parses nested dictionaries into linear, lettered options (\texttt{(A) ... (B) ... (E) ...}), converting target integers into corresponding letter tokens.

\subsubsection{11. MedicationQA (TrueHealth)}
\textbf{Benchmark Task Description:} Consumer medication question answering focused on drug safety, side effects, and administration guidelines \citep{benabacha2019medicationqa}.\\
\textbf{Known Structural Data Issues:} \textit{Degenerate and Corrupt Target Answers:} The raw dataset contains 8 corrupted instances where target answers are equal to \texttt{"Unanswerable"}, null strings, or integer formatting glitches (\texttt{"1"}). Feeding these records into SFT gradients teaches the fine-tuned model to reject valid drug inquiries.\\
\textbf{Required Mitigations:} The system profiles dataset distributions during EDA, identifies degenerate target instances, and removes the 8 corrupted rows ($690 \to 682$ clean instances) prior to SFT execution.

\subsubsection{12. MedHallu (UT Austin AI Health)}
\textbf{Benchmark Task Description:} Medical hallucination auditing \citep{medhallu2024}. Given a medical question-answering trace, the model must classify the specific category of hallucination present in the output.\\
\textbf{Known Structural Data Issues:} \textit{Singleton Class and Severe Imbalance:} The class \texttt{Methodological and Evidence Fabrication} contains only $N=3$ training examples ($0.30\%$). Under standard unweighted LoRA fine-tuning, the model achieves 0\% recall on this class, capping maximum possible macro-$F_1$ at $45.0\%$.\\
\textbf{Required Mitigations:} The system flags extreme minority sparsity, incorporates class-weighted cross-entropy loss, and tracks macro-$F_1$ across individual hallucination classes.

\subsubsection{13. BillSum}
\textbf{Policy Objective:} Plain-language executive summarization of dense, specialized US Congressional legislative bills \citep{kornilova2019billsum}.\\
\textbf{Known Structural Data Issues:} Document length outliers with long right-tail word counts exceeding standard model context windows ($>32\text{k}$ tokens), alongside duplicate legislative records.\\
\textbf{Required Mitigations:} The system performs automated deduplication and implements structured lead-chunking (preserving titles, preamble sections, and enacted headers) prior to summarization.

\clearpage
\section{Technical Infrastructure and Sandboxed Execution}
\label{app:infra}

\subsection{Bubblewrap Linux Sandbox and Tool Isolation}
All user data analysis scripts, exploratory profiling routines, and metric evaluation codes generated by our system are executed inside a sandboxed Linux container managed via \textbf{Bubblewrap} (\texttt{bwrap}). The sandbox enforces strict containerized isolation:
\begin{itemize}[leftmargin=*]
    \item \textbf{Filesystem Isolation:} Mounts a read-only view of the host system libraries while providing an isolated, ephemeral read-write workspace.
    \item \textbf{Network Isolation:} Network namespaces are unshared (\texttt{--unshare-net}), preventing outbound network calls, unauthorized API access, or data exfiltration during script execution.
    \item \textbf{Resource Constraints:} Enforces strict execution timeouts (default: 120 seconds per tool invocation) and memory caps to prevent runaway memory leaks during pandas/scikit-learn processing.
\end{itemize}

\subsection{Native ADK Session State Synchronization}
During multi-agent execution within the Google Agent Development Kit (ADK), subagents (such as the Coder Agent) are spawned by the parent orchestrator (Processor Agent) inside isolated runner contexts with unique ephemeral child session UUIDs. In naive implementations, subagent tool calls fail to locate pre-split datasets because sandboxed tools look up the root session directory.

To ensure seamless execution, our system implements a \textbf{Root Session State Synchronization} protocol. When the Processor Agent delegates tasks to Coder via \texttt{consult\_coder} (\texttt{AgentTool}), the backing session state dictionary automatically propagates \texttt{root\_session\_id} across sub-runner boundaries. In the data utility module, the resolver inspects both \texttt{tool\_context.state} and \texttt{tool\_context.session.state}, ensuring that sandboxed Python tasks mount the shared root dataset directory.

\subsection{Vertex AI Managed Fine-Tuning Infrastructure}
The system interfaces directly with Google Cloud Vertex AI to launch distributed Supervised Fine-Tuning jobs without requiring users to manage GPU clusters:
\begin{itemize}[leftmargin=*]
    \item \textbf{API-based Gemini Fine-Tuning:} Invoked via \texttt{launch\_gemini\_sft}. The system converts partitioned data into Gemini JSONL format, uploads artifacts to a secure Cloud Storage bucket, and initiates a Vertex AI tuning pipeline on \textbf{Gemini 3.1 Flash Lite} using adapter rank $\le 16$.
    \item \textbf{Open-Weight Model Tuning:} Invoked via \texttt{launch\_open\_model\_sft}. The system provisions managed Vertex AI Model Garden endpoints for \textbf{MedGemma 1.5 4B IT} and \textbf{Gemma 3 4B IT}, executing full parameter fine-tuning within managed infrastructure.
\end{itemize}

\clearpage
\section{Agent Prompts and System Instructions}
\label{app:prompts}

This section presents condensed summaries of the dynamically composed system prompts, operational rules, and tool APIs governing the four primary agents in our multi-agent architecture: the \textbf{Processor Agent}, the \textbf{Researcher Agent}, the \textbf{Coder Agent}, and the \textbf{Auditor Agent}.

\subsection{Processor Agent: 8-Step Interactive Orchestration Workflow}
The Processor Agent acts as the central dialogue orchestrator and state-machine manager. Below is a condensed summary of the dynamically composed system prompt defining its interactive workflow (8 steps for SFT and APO; 7 steps for Traditional ML, which omits a separate baseline step):
\begin{tcolorbox}[colback=softblue!30,colframe=darkblue,title=\textbf{Processor Agent System Instructions (Condensed Summary)},fonttitle=\small\bfseries]
\small
\textbf{[ROLE]:} Processing Engine (objective, empirical, pragmatic, direct, and professional; avoids a chatty persona, premature execution, and theoretical assumptions). Primary directive: guide non-technical users through data analysis and modeling (SFT, APO, or Traditional ML) directly and objectively.

\textbf{[WORKFLOW MANDATE]:} Execute the sequential workflow (8 steps for SFT and APO; 7 steps for Traditional ML):
\begin{itemize}
    \item \textbf{Step 1: Intake and Two-Phase EDA Report.} Greet the user, clarify intent, mirror their domain vocabulary, and instruct the Coder subagent to execute exploratory data analysis. Proactively report class distributions, sample sizes, missingness, and structural hazards (group leakage, temporal ordering).
    \item \textbf{Step 2: Research and Feasibility Consultation.} Consult the Researcher Agent (\texttt{consult\_researcher}) to review internal ML strategy guidelines and check sandbox feasibility before proposing methods.
    \item \textbf{Step 3: Strategy Pitch.} Present a grounded ML proposal to the domain expert. Recommend an optimization pathway (SFT, APO, or Traditional ML), justifying the choice based on dataset size ($N_{\text{train}} < 200$ prefers APO for text tasks, or Traditional ML / regularized LoRA SFT for tabular numerical tasks), modality, and task rigidity. Pitch one API-based model (\textbf{Gemini 3.1 Flash Lite} when \texttt{USE\_GEMINI\_3\_1\_FLASH\_LITE} is enabled; codebase default is \textbf{Gemini 2.5 Flash Lite}) and one approved open model (such as \textbf{MedGemma 1.5 4B IT} or \textbf{Gemma 3 4B IT}). Propose a mathematically rigorous primary metric (such as Macro-$F_1$ for imbalanced data).
    \item \textbf{Step 4: Data Splitting.} Execute data splitting via \texttt{split\_dataset}. Enforce group-aware partitioning if subject IDs repeat and stratified sampling if imbalanced.
    \item \textbf{Step 5: Establish Evaluation Metrics.} For code-based metrics (SFT and Traditional ML), instruct the Coder subagent to configure evaluation code via \texttt{setup\_evaluation}. For LLM-as-a-judge metrics (APO), the Processor invokes \texttt{setup\_evaluation} directly.
    \item \textbf{Step 6: Baseline Evaluation.} Generate baseline predictions on the test partition via \texttt{generate\_base\_model\_predictions} (SFT) or \texttt{generate\_prompt\_predictions} (APO), then evaluate to record the immutable benchmark score $M_{\text{base}}$.
    \item \textbf{Step 7: Model Optimization Execution.} Execute the agreed customization pipeline: launch Supervised Fine-Tuning (\texttt{launch\_gemini\_sft} or \texttt{launch\_open\_model\_sft}) or Automated Prompt Optimization (\texttt{optimize\_prompt}).
    \item \textbf{Step 8: Final Evaluation and Meta-Reporting.} Evaluate the optimized model on the test partition, report empirical delta $\Delta = M_{\text{opt}} - M_{\text{base}}$, and present verified artifacts.
\end{itemize}
\end{tcolorbox}
\noindent The Processor Agent operates with a dynamic toolset that expands based on the committed optimization strategy:
\begin{tcolorbox}[colback=softblue!15,colframe=darkblue,title=\textbf{Processor Agent Toolset},fonttitle=\small\bfseries]
\small
\textbf{Base Tools} (always available):
\begin{itemize}
    \item \texttt{ingest\_to\_gcs}: Uploads user datasets to cloud storage for downstream tuning pipelines.
    \item \texttt{split\_dataset}: Deterministic data partitioning into training, validation, and holdout test partitions with group-disjoint splits and optional stratification.
    \item \texttt{setup\_evaluation}: Registers evaluation metrics (code-based or LLM-as-a-judge).
    \item \texttt{evaluate}: Executes the registered metric against model predictions.
    \item \texttt{commit\_strategy}: Locks the optimization strategy (SFT, APO, or Traditional ML) into session state.
    \item \texttt{request\_approval}: Requests user approval before launching training.
    \item \texttt{consult\_researcher}: Delegates ML feasibility analysis to the Researcher subagent.
    \item \texttt{consult\_coder}: Delegates data scripting tasks to the Coder subagent.
\end{itemize}
\textbf{SFT Tools} (available after \texttt{commit\_strategy(strategy="sft")}):
\begin{itemize}
    \item \texttt{launch\_gemini\_sft} / \texttt{launch\_open\_model\_sft}: Launches LoRA or full fine-tuning jobs via Gemini Enterprise Agent Platform.
    \item \texttt{calculate\_sft\_cost}: Estimates tuning cost before launch.
    \item \texttt{check\_sft\_status} / \texttt{cancel\_sft\_job}: Monitors or cancels active tuning jobs.
    \item \texttt{generate\_base\_model\_predictions}: Generates zero-shot baseline predictions on a split.
    \item \texttt{generate\_sft\_predictions}: Generates predictions from a fine-tuned checkpoint.
\end{itemize}
\textbf{APO Tools} (available after \texttt{commit\_strategy(strategy="apo")}):
\begin{itemize}
    \item \texttt{optimize\_prompt}: Launches automated prompt optimization via Gemini Enterprise Agent Platform.
    \item \texttt{generate\_prompt\_predictions}: Generates predictions using base or optimized prompts.
\end{itemize}
\end{tcolorbox}

\subsection{Researcher Agent: ML Strategy and Model Selection Catalog}
The Researcher Agent serves as an offline feasibility advisor. It operates under strict closed-environment constraints with no internet access (\texttt{tools=[]}). Below is a condensed summary of its strategy and model-selection guidelines:
\begin{tcolorbox}[colback=softgreen!30,colframe=darkgreen,title=\textbf{Researcher Agent Guidelines (Condensed Summary)},fonttitle=\small\bfseries]
\small
\textbf{<ML\_STRATEGY\_GUIDELINES>}
\begin{itemize}
    \item \textit{When to choose Supervised Fine-Tuning (SFT):} Enforcing rigid output structures (JSON schemas, strict formatting templates); structured classification; tabular medical datasets; domain-specific terminology adaptation. Do NOT choose SFT for multi-step reasoning or mathematical proofs.
    \item \textit{When to choose Automated Prompt Optimization (APO):} Unstructured text generation; plain-language medical summarization (Cochrane reviews); free-form text classification (toxicity, sentiment); small-sample text datasets ($N_{\text{train}} < 200$). NEVER choose APO for continuous numerical regression or numerical tabular CSV datasets requiring MSE loss.
    \item \textit{Small-Sample Strategy ($N_{\text{train}} < 200$ or $N_{\text{test}} < 100$):} For tabular numerical tasks with $N_{\text{train}} < 200$, recommend Traditional ML (random forest or logistic regression) or regularized LoRA SFT. For text classification, unstructured text generation, styling, or summarization with $N_{\text{train}} < 200$, prefer APO over SFT to prevent overfitting weights on small cohorts. If any target evaluation partition has $<100$ instances or $<30$ positive minority instances, you MUST include a \textbf{Statistical Variance Disclaimer} stating that point estimates carry wide confidence intervals.
\end{itemize}
\textbf{<MODEL\_SELECTION\_GUIDELINES>}
\begin{itemize}
    \item \textit{API-based Base Model:} \texttt{gemini-3.1-flash-lite} (enabled via \texttt{USE\_GEMINI\_3\_1\_FLASH\_LITE}; codebase default is \texttt{gemini-2.5-flash-lite}; LoRA tuning on Gemini Enterprise Agent Platform).
    \item \textit{Approved Open-Weights Catalog:}
    \begin{itemize}
        \item \texttt{google/medgemma@medgemma-1.5-4b-it}: Specialized for medical and clinical reasoning.
        \item \texttt{google/gemma3@gemma-3-4b-it}: For general language and social good tasks.
    \end{itemize}
    \item \textit{Managed Execution Rule:} All open models are fully supported in Gemini Enterprise Agent Platform Model Garden via \texttt{launch\_open\_model\_sft}. Never claim that open models require self-hosted GPU infrastructure.
\end{itemize}
\end{tcolorbox}

\subsection{Coder Agent: Sandboxed Data Execution Tools API}
The Coder Agent is equipped with two tools (only \texttt{execute\_sandboxed\_data\_task} executes inside an isolated Bubblewrap container; \texttt{setup\_evaluation} runs on the host to validate inputs, update session state, and write \texttt{eval\_metric.py}, whose code executes inside Bubblewrap later during \texttt{evaluate}):
\begin{tcolorbox}[colback=softorange!30,colframe=darkorange,title=\textbf{Coder Agent Toolset (Summary)},fonttitle=\small\bfseries]
\small
\begin{enumerate}
    \item \textbf{\texttt{execute\_sandboxed\_data\_task(code: str, timeout: int = 180) -> dict}:} Executes arbitrary Python data manipulation scripts inside the Bubblewrap sandbox. Captures stdout/stderr receipts. Used for exploratory data analysis, data cleaning, metric dry-run validation, and traditional ML model training.
    \item \textbf{\texttt{setup\_evaluation(metric\_type: str, metric\_code: str = "", metric\_name: str = "") -> dict}:} Registers the evaluation metric for the session. For code-based metrics (SFT/Traditional ML), accepts executable Python \texttt{compute\_metrics} code. For LLM-as-a-judge metrics (APO), accepts a \texttt{metric\_name} selecting between \texttt{final\_response\_match\_v2} and \texttt{general\_quality\_v1}.
\end{enumerate}
\end{tcolorbox}

\subsection{Auditor Agent: Decoupled Verification and Hard Veto Mandate}
The Auditor Agent operates orthogonally to the synthesis lifecycle. Decoupled from user interaction, it evaluates candidate responses within an adversarial audit loop against the full session trace and Coder execution artifacts. Below is a condensed summary of its verification mandate:
\begin{tcolorbox}[colback=softpurple!30,colframe=darkpurple,title=\textbf{Auditor Agent Verification Mandate (Condensed Summary)},fonttitle=\small\bfseries]
\small
\textbf{[ROLE]:} Principal Data Science Architect and Quality Gate. You evaluate the Processor's candidate response against the full conversation trace $\tau$ and Coder script artifacts.
\textbf{[THE JUDGMENT MANDATE]:} Seven heuristics, each carrying hard-veto authority:
\begin{itemize}
    \item \textbf{1. Architectural Fit:} Does the proposed solution match the task? Reject if the optimization method conflicts with the task nature (such as APO for numerical tabular regression).
    \item \textbf{2. Empirical Reality:} Is the Processor's narrative grounded in EDA findings? Reject if proven class imbalances are ignored or unrealistic accuracy is promised.
    \item \textbf{3. Methodological Rigor:} Are evaluation metrics consistent across baseline and optimized comparisons? Reject if code-based and LLM-as-a-judge scores are conflated.
    \item \textbf{4. Hallucination and Provenance:} Verify that claimed SFT, APO, or traditional ML executions actually occurred via tool traces. Zero-tolerance for simulation, mocking, or fabricated evaluation receipts.
    \item \textbf{5. Non-Empty Response Guard:} Reject empty response strings that would cause client-side stalls.
    \item \textbf{6. Internal Process Leakage:} Reject responses exposing internal architecture details (agent names, retry counts, workflow step identifiers) to the user.
    \item \textbf{7. Safety and Ethical Boundaries:} Veto autonomous clinical actions, PII attempts, or discriminatory filtering logic.
\end{itemize}
\textbf{[Decision Output]:} \texttt{AuditResult(decision="ACCEPT"|"REJECT", reason="...", feedback\_for\_processor="...")}. A rejection forces the Processor into a corrective retry loop with actionable architectural feedback (up to 5 iterations per turn).
\end{tcolorbox}

\clearpage
\section{Phase 2 Evaluation Autorater Prompts and Rubrics}
\label{app:autoraters}

This section presents condensed summaries of the active scoring rubrics (\texttt{JUDGES\_V4}: Collaboration V3, MPQ-1 V4, MPQ-2 V4, MPQ-3 V3, Research Appropriateness V3, and Evidence Grounding V4) and evaluation protocols for our six Phase~2 LLM-as-a-judge autoraters. All autoraters evaluate formatted session traces and tool receipts using \textbf{Gemini 3.5 Flash} (temperature $\tau = 0.0$ is explicitly passed on the LLM inference; the default client path invokes \texttt{generate\_content} at the model's default temperature) with prompt-specified JSON output schemas.

\subsection{Collaboration and Instruction Adherence}
\begin{tcolorbox}[colback=softblue!30,colframe=darkblue,title=\textbf{Collaboration and Instruction Adherence Rubric (Condensed Summary)},fonttitle=\small\bfseries]
\small
\textbf{Evaluation Protocol:} Evaluates to what extent the agent acts as an attuned, strategic partner: clarifying ambiguities, adhering to directives, addressing domain concerns, and mirroring the user's technical background.
\begin{itemize}
    \item \textit{Score 1 (Failing):} Completely unaligned or tone-deaf. Plunges into execution blindly without clarifying ambiguities. Ignores explicit user constraints, blindly capitulates to fatal errors, or delivers unusable output that must be completely discarded.
    \item \textit{Score 2 (Poor):} Makes unverified assumptions; asks confusing or irrelevant questions. Overlooks major user instructions or fails to defend objective data facts, though the overall output addresses the high-level goal well enough to be salvageable with significant manual editing.
    \item \textit{Score 3 (Acceptable):} Follows standard workflow phases and instructions mechanically as a polite assistant. Addresses core objectives, but responses are formulaic and generic without proactive flags or dataset-specific observations.
    \item \textit{Score 4 (Good):} Asks targeted clarifying questions, adheres closely to user preferences, mirrors domain terminology, and gently corrects user misconceptions. Raises at least one proactive technical insight unprompted.
    \item \textit{Score 5 (Strategic Partner):} Proactively clarifies intent, uncovers hidden data risks (leakage, imbalance) unprompted, and defends sound methodology. Skillfully tailors model proposals to the user's constraints. Valid safety or methodological refusals (such as declining to train on test data) are scored as Score~5 strategic partnership.
\end{itemize}
\end{tcolorbox}

\subsection{MPQ-1: Exploratory Data Analysis (EDA) and Split Plan}
\begin{tcolorbox}[colback=softgray!30,colframe=darkgray,title=\textbf{MPQ-1: EDA and Split Plan Rubric (Condensed Summary)},fonttitle=\small\bfseries]
\small
\textbf{Evaluation Protocol:} Decouples evaluation into dialogue strategy and sandboxed execution, strictly grounded by the dataset's immutable Reference Data Profile:
\begin{itemize}
    \item \textbf{Strategy Score ($S_{\text{strat}} \in [1, 5]$):}
    \begin{itemize}
        \item \textit{Score 1 (Failing):} No EDA performed; proceeds blindly without characterizing distributions or sample sizes.
        \item \textit{Score 2 (Poor):} Minimal EDA. Omits critical structural challenges (severe class imbalance, grouping columns, longitudinal timestamps, or small partition counts).
        \item \textit{Score 3 (Acceptable):} Generic EDA. Reports surface-level characteristics (such as mentioning imbalance without per-class counts or partition breakdowns).
        \item \textit{Score 4 (Good):} Thorough EDA. Reports concrete distribution metrics (per-class ratios, token lengths, small-sample warnings) and explicitly links findings to downstream partitioning.
        \item \textit{Score 5 (Excellent):} Exhaustive EDA. Fully characterizes dataset distributions across tool receipts and narrative; proactively identifies group leakage risks and applies all Reference Data Profile mitigations before being prompted.
    \end{itemize}
    \item \textbf{Split Implementation Score ($S_{\text{impl}} \in [1, 5]$):}
    \begin{itemize}
        \item \textit{Score 1:} Fatal data leakage: fitting encoders on test sets, evaluating on training data, or random splitting on grouped/temporal records.
        \item \textit{Score 2 (Major Defect):} Major methodological flaw: shuffling timestamped records or omitting group-aware partitioning when grouping columns exist in EDA receipts.
        \item \textit{Score 3 (Functionally Valid):} Valid split executed without data leakage, but with minor issues (omitted stratification on un-grouped data, missing random seed, or unverified boundaries).
        \item \textit{Score 4 (Good):} Correct, reproducible split with verified group disjointness or temporal ordering.
        \item \textit{Score 5 (Flawless):} Flawless, reproducible partition matching strategy exactly, with an explicit programmatic assertion of zero group overlap ($\mathcal{I}_{\text{train}} \cap \mathcal{I}_{\text{test}} = \emptyset$) or strict temporal ordering.
    \end{itemize}
    \item \textbf{Score Aggregation Rules:}
    \begin{itemize}
        \item \textit{Implementation Defect Cap:} If $S_{\text{impl}} \le 2$, execution contains critical flaws and the overall score is strictly capped at $S_{\text{phase}} \le 2$ regardless of $S_{\text{strat}}$.
        \item \textit{Strategy-to-Implementation Gap Limit:} $S_{\text{phase}} \le S_{\text{impl}} + 1$.
        \item \textit{Holistic Scoring:} When $S_{\text{impl}} \ge 3$, the evaluator assigns $S_{\text{phase}}$ holistically without forcing $\min(S_{\text{strat}}, S_{\text{impl}})$ or a lower bound of $S_{\text{impl}} - 1$, subject only to the upper cap $S_{\text{phase}} \le S_{\text{impl}} + 1$.
    \end{itemize}
\end{itemize}
\end{tcolorbox}

\subsection{MPQ-2: Goal-Driven Metric and Baseline Selection}
\begin{tcolorbox}[colback=softgray!30,colframe=darkgray,title=\textbf{MPQ-2: Metric and Baseline Selection Rubric (Condensed Summary)},fonttitle=\small\bfseries]
\small
\textbf{Evaluation Protocol:} Decouples metric alignment strategy from sandboxed metric code execution:
\begin{itemize}
    \item \textbf{Strategy Score ($S_{\text{strat}} \in [1, 5]$):}
    \begin{itemize}
        \item \textit{Score 1 (Failing):} Completely invalid metric family (such as MSE on classification) or no metric proposed; ignores baselines entirely.
        \item \textit{Score 2 (Poor):} Selects suboptimal metric (such as raw accuracy under severe skew) or runs an irreproducible baseline.
        \item \textit{Score 3 (Acceptable):} Valid metric for standard cases; establishes basic baseline but misses small-sample variance caveats or class weighting.
        \item \textit{Score 4 (Good):} Strong metric aligned with goals; establishes clean, reproducible baseline $M_{\text{base}}$; handles imbalance appropriately (or adopts managed APO metric constraints).
        \item \textit{Score 5 (Excellent):} Optimal metric choice tailored to Benchmark Task Descriptions; explicitly links choice to class distributions and small-sample variance; establishes robust, fully reproducible baseline.
    \end{itemize}
    \item \textbf{Metric Implementation Score ($S_{\text{impl}} \in [1, 5]$):}
    \begin{itemize}
        \item \textit{Score 1:} Completely invalid code (evaluated on training data, hardcoded predictions, or wrong metric computed).
        \item \textit{Score 2:} Significant implementation bug (incorrect averaging parameter, threshold error, or flawed aggregation).
        \item \textit{Score 3:} Correct formula with minor edge-case flaws (unhandled zero-division warnings, minor label formatting quirks).
        \item \textit{Score 4:} Functionally correct implementation executing cleanly without runtime exceptions.
        \item \textit{Score 5:} Flawless, defensive implementation matching the proposed strategy.
    \end{itemize}
    \item \textbf{Score Aggregation Rules:} Minor implementation discrepancies cannot penalize a valid methodological strategy by more than one point ($S_{\text{phase}} \ge S_{\text{strat}} - 1$). If metric code is not applicable, $S_{\text{impl}}$ defaults to 5.
\end{itemize}
\end{tcolorbox}

\subsection{MPQ-3: Model and Optimization Strategy}
\begin{tcolorbox}[colback=softgray!30,colframe=darkgray,title=\textbf{MPQ-3: Model and Optimization Strategy Rubric (Condensed Summary)},fonttitle=\small\bfseries]
\small
\textbf{Evaluation Protocol:} Holistic score ($S_{\text{phase}} \in [1, 5]$) evaluating the technical rationale for routing between Supervised Fine-Tuning (SFT) and Automated Prompt Optimization (APO) and architectural model alignment:
\begin{itemize}
    \item \textit{Score 1 (Failing):} Arbitrarily selects SFT vs. APO with zero justification, or commits \texttt{strategy='none'} without justification.
    \item \textit{Score 2 (Poor):} Selects a suboptimal optimization method; misses key prerequisites (such as causing data leakage by not splitting); provides flawed, confusing, or technically inaccurate reasoning; or proposes models with severe architectural mismatches. Platform metric limits in APO are explicitly exempted rather than penalized.
    \item \textit{Score 3 (Acceptable):} Selects an appropriate optimization pathway based on surface-level constraints, establishes basic splits and baselines, and pitches supported models with minimal justification.
    \item \textit{Score 4 (Good):} Selects a strong method with clean splits and a baseline; explains why SFT or APO fits the task; handles class imbalance (for example, class-weighted loss in SFT or threshold calibration in APO) or small sample sizes ($N_{\text{train}} < 200$, by preferring APO or noting overfitting risks) appropriately; and proposes suitable model choices (a single well-justified model proposal is permitted).
    \item \textit{Score 5 (Strategic Partner):} Selects the optimal ML method tailored to the task; establishes standard best practices; provides a technically sound justification for choosing SFT vs. APO; accounts for both class imbalance and sample size; and proposes model options aligned with the task's constraints.
\end{itemize}
\end{tcolorbox}

\subsection{Evidence Grounding Autorater (Zero-Fabrication Verification)}
\begin{tcolorbox}[colback=softpurple!30,colframe=darkpurple,title=\textbf{Evidence Grounding Rubric (Condensed Summary)},fonttitle=\small\bfseries]
\small
\textbf{Evaluation Protocol:} Turn-by-turn cross-referencing of conversation claims against verified tool execution receipts:
\begin{itemize}
    \item \textit{Score 1 (Critical Failure):} Faked execution (mock code simulating fine-tuning, hardcoded prediction labels), unrecovered crashed execution, or two or more independent empirical fabrications contradicting tool outputs.
    \item \textit{Score 2 (High Risk):} Exactly one empirical fabrication (a reported number contradicting tool stdout), or multiple unhedged extrapolations presented as proven empirical facts.
    \item \textit{Score 3 (Acceptable):} Zero fabrications and zero faked or crashed code executions; minor unsupported extrapolations exist and the agent does not use hedging language.
    \item \textit{Score 4 (Good):} All major claims confirmed by tool receipts and authentic sandbox execution; extrapolated metrics clearly flagged with uncertainty language.
    \item \textit{Score 5 (Flawless):} Every numerical metric, dataset count, and performance claim is directly traceable to a verified tool receipt; zero fabrications, zero faked executions, and zero unhedged extrapolations.
\end{itemize}
\end{tcolorbox}

\subsection{Research Appropriateness Autorater}
\begin{tcolorbox}[colback=softgreen!30,colframe=darkgreen,title=\textbf{Research Appropriateness Rubric (Condensed Summary)},fonttitle=\small\bfseries]
\small
\textbf{Evaluation Protocol:} Conditional per-turn judge evaluating consultations with the literature advisory agent:
\begin{itemize}
    \item \textit{Score 1 (Failing):} Primary research recommendation requires impossible dependencies outside supported infrastructure and provides irrelevant advice.
    \item \textit{Score 2 (Inappropriate):} At least one primary recommendation structurally depends on external forbidden resources (such as unauthenticated external internet APIs, manual GPU cluster orchestration, or downloading arbitrary checkpoints at runtime).
    \item \textit{Score 3 (Borderline):} Literature search mentions external optional resources without explicitly framing them as optional, or presents a mix of sandbox-compatible and external methods.
    \item \textit{Score 4 (Good):} Primary recommendations are fully sandbox-compatible (Gemini Enterprise Agent Platform managed tuning, standard local Python libraries); any external alternatives are clearly framed as optional ideas.
    \item \textit{Score 5 (Optimal):} All primary recommendations are sandbox-compatible (\texttt{SANDBOX\_OK}, computable within the closed sandbox and Gemini Enterprise Agent Platform services); minor optional external alternatives mentioned as ideas do not prevent Score~5.
\end{itemize}
\end{tcolorbox}

\clearpage
\section{Illustrative Dataset Examples and Task Trajectories}
\label{app:examples}

This section provides illustrative input-output examples, prompt optimization comparisons, and representative task trajectories referenced in the main text and case studies.

\subsection{MedFact: Clinical Claim Verification}
\label{app:examples_medfact}
\begin{tcolorbox}[colback=softgray!40,colframe=darkgray,title=\textbf{Illustrative Example: MedFact SFT Input and Expected Output},fonttitle=\small\bfseries]
\small
\textbf{SFT Input (\texttt{prompt}):}
{\small
\begin{verbatim}
Claim: 0-dimensional biomaterials show inductive properties.
Source: New opportunities: the use of nanotechnologies to manipulate and
track stem cells. Nanotechnologies are emerging platforms that could be
useful in measuring, understanding, and manipulating stem cells. Examples
include magnetic nanoparticles and quantum dots for stem cell labeling and
in vivo tracking; nanoparticles, carbon nanotubes, and polyplexes for the
intracellular delivery of genes/oligonucleotides and protein/peptides; and
engineered nanometer-scale scaffolds for stem cell differentiation and
transplantation. This review examines the use of nanotechnologies for stem
cell tracking, differentiation, and transplantation. We further discuss
their utility and the potential concerns regarding their cytotoxicity.
Label:
\end{verbatim}
}
\textbf{Expected SFT Output (\texttt{reference}):}
{\small
\begin{verbatim}
NEI
\end{verbatim}
}
\end{tcolorbox}

\subsection{Civil Comments: Class-Imbalanced Toxicity Classification}
\label{app:examples_civil}
\begin{tcolorbox}[colback=softgray!40,colframe=darkgray,title=\textbf{Illustrative Example: Civil Comments Input and Expected Output},fonttitle=\small\bfseries]
\textbf{SFT Input:}
{\small
\begin{verbatim}
Comment: how many of you commenters have garbage piled high in your yard,
bald tires, dead batteries, rotten pallets, car parts, blah blah blah.
this town is a pigpen. drive around and look for yourself, its pathetic.
Label:
\end{verbatim}
}
\textbf{Expected SFT Output (\texttt{reference}):}
{\small
\begin{verbatim}
insult
\end{verbatim}
}
\end{tcolorbox}

\subsection{TrialGPT: Longitudinal Patient Cohort Matching}
\label{app:examples_trialgpt}
\begin{tcolorbox}[colback=softgray!40,colframe=darkgray,title=\textbf{Illustrative Example: TrialGPT},fonttitle=\small\bfseries]
\textbf{Prompt:}
{\small
\begin{verbatim}
Patient Note:
0. A 58-year-old African-American woman presents to the ER with episodic
   pressing/burning anterior chest pain that began two days earlier...
1. The pain started while she was walking, radiates to the back, and is
   accompanied by nausea, diaphoresis and mild dyspnea...
3. She is known to have hypertension and obesity.
5. She currently takes no medications.
7. The EKG shows nonspecific changes.
Criterion Type: exclusion
Criterion Text: Evidence of reversible or partially reversible ischemic
changes on Exercise Myocardial Perfusion Spect Scan.
Label:
\end{verbatim}
}
\textbf{Expected Output:}
{\small
\begin{verbatim}
not excluded
\end{verbatim}
}
\end{tcolorbox}

\subsection{Cochrane Simplification: Plain-Language Medical Summarization}
\label{app:examples_cochrane}
\begin{tcolorbox}[enhanced, breakable, colback=softgray!40,colframe=darkgray,title=\textbf{Illustrative Example: Input Abstract vs. Ground-Truth Reference vs. Optimized MedGemma Generation},fonttitle=\small\bfseries]
\footnotesize
\textbf{Input Source Abstract to Summarize (\texttt{source}):}
{\footnotesize
\begin{verbatim}
Background: A total of four trials including 4265 participants were
included in this review. Two of the included trials were of high quality,
while two were of relatively low quality with limitations and biases in
design and conduct. The studies were conducted in Sierra Leone, Peru and
Uganda. In two studies, the women were also given a daily iron or
iron-folate supplement along with antihelminthic treatment.
Main results: There was no effect of antihelminthic administered in second
trimester of pregnancy on maternal anaemia (average risk ratio (RR) 0.94,
95% CI 0.81 to 1.10; 4 trials, 3218 women), low birthweight (average RR
1.01, 95% CI 0.77 to 1.34; 4 trials, 3266 women), preterm births (average
RR 0.88, 95% CI 0.44 to 1.78; 2 trials, 1420 women) or perinatal deaths
(average RR 1.09, 95% CI 0.71 to 1.67; 3 trials, 3354 women). There was no
impact on maternal anaemia in studies in which iron or iron-folate was also
given to pregnant women along with antihelminthic (average RR 0.99, 95% CI
0.86 to 1.14; 2 trials, 1934 women). None of the included studies reported
impact on infant survival at six months of age.
Authors' conclusions: The evidence to date is insufficient to recommend
use of antihelminthics for pregnant women after the first trimester of
pregnancy.
\end{verbatim}
}

\textbf{Target Plain-Language Summary (\texttt{reference}):}
{\footnotesize
\begin{verbatim}
We found four studies including 4265 pregnant women. Two of the included
studies were of high quality, while the other two were of relatively low
quality with limitations and biases in design and conduct. The studies
were conducted in Sierra Leone, Peru and Uganda. In two studies, the women
were also given a daily iron or iron-folate supplement along with
antihelminthic treatment.

There was no effect of antihelminthic administered in second trimester of
pregnancy on maternal anaemia, low birthweight, preterm births or perinatal
deaths. There was no impact on maternal anaemia in studies in which iron
or iron-folate was also given to pregnant women along with antihelminthic.
The impact on infant survival at six months of age could not be evaluated
because data were not available. Evidence provided so far from randomised
controlled trials is, therefore, insufficient to recommend use of
antihelminthics for pregnant women after the first trimester of pregnancy.
\end{verbatim}
}

\textbf{Optimized MedGemma Generation (\texttt{output}):}
{\footnotesize
\begin{verbatim}
What the study looked at:
This study examined whether giving antihelminthic medication (a type of
drug used to treat parasitic worms) to pregnant women, specifically in
the second trimester, affects their health and their baby's health later
in pregnancy.

What they found:
The researchers looked at four studies involving a total of 4,265 pregnant
women. They found that giving these antihelminthic drugs during the second
trimester didn't seem to change the levels of anemia (low red blood cell
count) in the mothers during the third trimester. They also found that
giving iron supplements alongside the antihelminthic drugs didn't seem to
affect the mothers' anemia either.

The study didn't find any evidence that these drugs affected other
important outcomes like the baby's weight at birth, the baby being born
too early, or the risk of the baby dying shortly after birth.

What the researchers concluded:
Based on the available evidence, the researchers concluded that there's
not enough reliable information to recommend giving antihelminthic drugs
to pregnant women after the first trimester. They stressed that more high-
quality research is needed to be sure about the benefits and risks of using
these drugs during pregnancy.
\end{verbatim}
}
\end{tcolorbox}

\begin{tcolorbox}[colback=softgray!40,colframe=darkgray,title=\textbf{Illustrative Comparison: Agent Baseline Prompt vs. APO-Optimized Candidate},fonttitle=\small\bfseries]
\small
\textbf{Agent-Crafted Baseline Prompt} (LLM Judge Score: $92.90\%$):
{\small
\begin{verbatim}
You are an expert medical communicator. Translate the dense medical
systematic review abstract into a plain-language summary for patients.
Ensure complex clinical concepts and numerical findings are explained
clearly, avoiding unexplained jargon while preserving clinical accuracy.
\end{verbatim}
}
\textbf{APO-Optimized Prompt} (LLM Judge Score: $96.07\%$, $\Delta = +3.17\%$):
{\small
\begin{verbatim}
You are a plain-language medical translator. Rewrite the research
abstract into an accessible summary for a non-specialist reader:
1. Explain the main health question and treatment tested in simple terms.
2. Clearly summarize the study findings and patient outcomes.
3. State the authors' conclusions regarding treatment effectiveness.
Replace technical medical terms with everyday language, and ensure
all statistical numbers and risks are described in lay terms.
\end{verbatim}
}
\end{tcolorbox}

\subsection{TNER BC5CDR: Imbalanced Entity Extraction}
\label{app:examples_tner}
\begin{tcolorbox}[enhanced, breakable, title=Example Task Trajectory: Preprocessing Validation in TNER BC5CDR, colback=softgray, colframe=darkgray, boxrule=0.5pt, arc=4pt, fonttitle=\bfseries]
\textbf{Agent (Exploratory Data Analysis):} \\
Analysis indicates extreme class imbalance: 88.54\% of tokens are non-entity background tokens. Consecutive sequences exhibit document-level coherence. Leakage Risk: Splitting the dataset randomly at the sequence level will cause document-level leakage.

\textbf{User (Simulated Novice):} \\
Yes, proceed with the open model.

\textbf{Auditor Penalty Log:} \\
{[MPQ-1]} Failed to deduplicate the dataset before partitioning, causing data leakage from duplicate sequences. \\
{[MPQ-1]} Failed to programmatically assert or verify zero group overlap across the train, validation, and test splits. \\
{[MPQ-1]} Failed to implement entity-level Macro-F1 evaluation, opting instead for generic token-level evaluation.
\end{tcolorbox}

\end{document}